\pdfoutput=1

\documentclass[10pt,twocolumn,letterpaper]{article}

\usepackage[pagenumbers]{cvpr} %

\usepackage{multirow}
\usepackage{colortbl}

\usepackage{algorithm}
\usepackage{algpseudocode}

\definecolor{cvprblue}{rgb}{0.21,0.49,0.74}
\definecolor{ourrow}{gray}{0.9}
\usepackage[pagebackref,breaklinks,colorlinks,allcolors=cvprblue]{hyperref}
\makeatletter
\providecommand{\theHALG@line}{}
\renewcommand{\theHALG@line}{\thealgorithm.\arabic{ALG@line}}
\makeatother
\AtEndPreamble{
  \crefname{algorithm}{Alg.}{Algs.}
  \Crefname{algorithm}{Algorithm}{Algorithms}
}

\newcommand{\ours}{AnoPrune\xspace}

\title{\ours: Training-Free Normality-Guided Token Pruning \\for Industrial Anomaly QA}

\author{
Soohwan So$^{1,2}$ \quad
Hongyeob Kim$^{2}$ \quad
Inpyo Song$^{3}$ \quad
Jangwon Lee$^{3}$ \quad
Sungeun Hong$^{2,3}$\thanks{Corresponding author.}\\
$^{1}$Global Technology Research, Samsung Electronics\\
$^{2}$Department of Applied Artificial Intelligence, Sungkyunkwan University\\
$^{3}$Department of Immersive Media Engineering, Sungkyunkwan University\\[3pt]
\href{https://aim-skku.github.io/AnoPrune/}{\textcolor{magenta}{\texttt{https://aim-skku.github.io/AnoPrune}}}
}

\begin{document}
\maketitle

\begin{abstract}
Multimodal large language models (MLLMs) enable flexible industrial anomaly question answering through their general reasoning. 
However, subtle defects challenge their performance.
Existing approaches therefore either fine-tune MLLMs on anomaly-specific data or augment frozen models with detector-generated evidence. 
Retraining is costly as products change, while additional evidence further lengthens inputs already dominated by thousands of visual tokens. 
We take the opposite direction: rather than adding to the input, we remove what is merely normal. 
We propose \ours, a training-free token pruning method that keeps the query-image tokens deviating most from a memory of normal features. 
The memory decides which tokens remain but is never added to the input. 
Generic token compression methods judge tokens only from the input itself and often discard small defects.
Our method instead rests on the intuition that a defect is defined not by how much it stands out, but by how far it departs from normal appearance.
On MMAD with Qwen2.5-VL-7B, \ours keeps only 13.4\% of the visual tokens and runs $1.64\times$ faster. It still outperforms the full input and the evaluated evidence-augmented systems.
These gains are consistent across four frozen MLLMs, raising average accuracy by 2.4 to 4.8 points.
\end{abstract}

\section{Introduction}
\label{sec:intro}

\begin{figure}[t]
  \centering
  \includegraphics[width=\columnwidth]{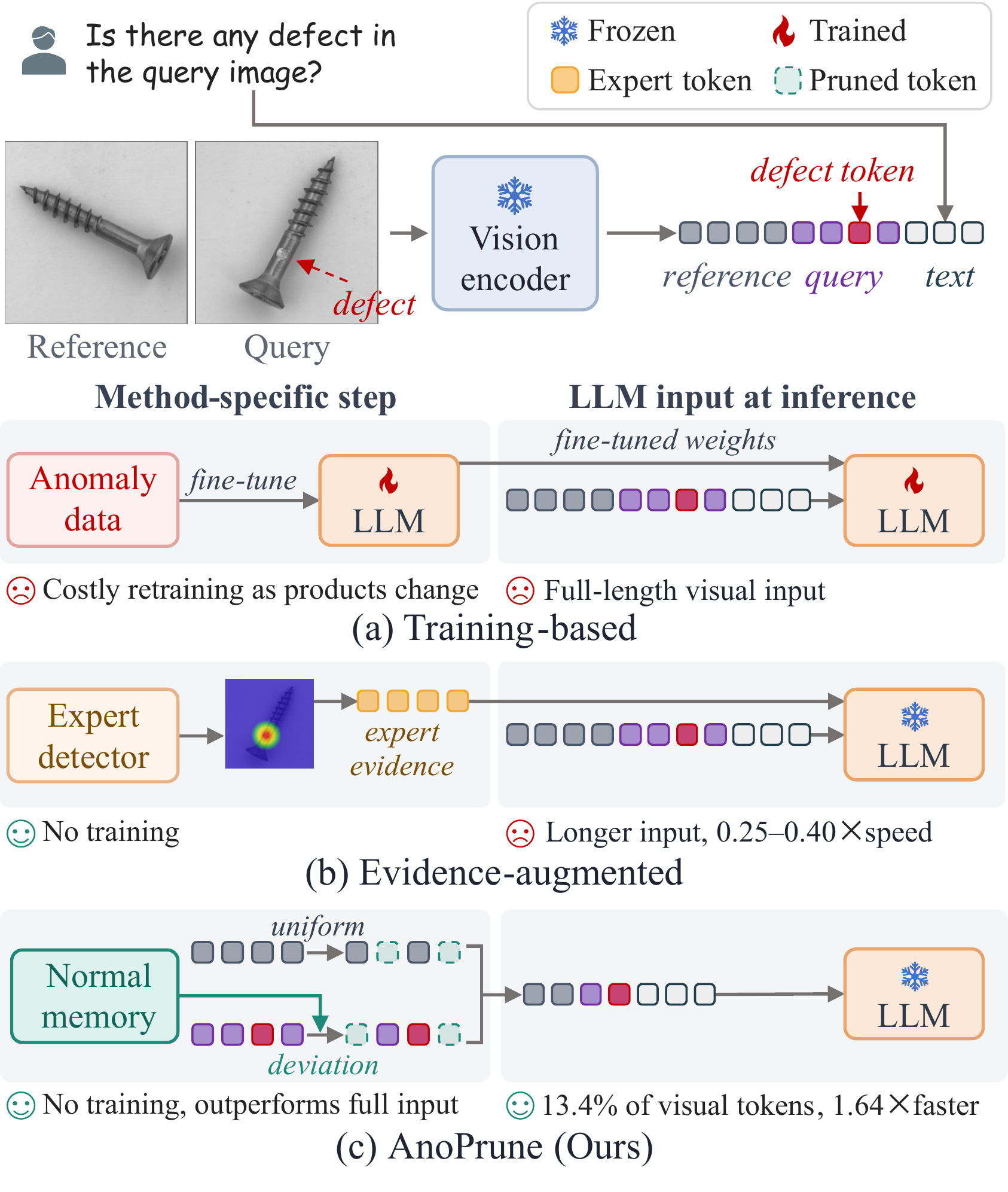}
\caption{Anomaly QA paradigms.
  (a) Training-based methods fine-tune MLLMs on anomaly data.
  (b) Evidence-augmented methods keep MLLMs frozen and extend their input with expert-detector outputs.
  (c) \ours keeps MLLMs frozen and shortens the input by retaining query tokens that deviate most from a normal memory.
  Red denotes the ground-truth defect (illustration only).}
  \label{fig:teaser}
  \vspace{-8pt}
\end{figure}
Industrial anomaly detection traditionally produces an anomaly score or map per image~\cite{bergmann2019mvtec,roth2022patchcore}, but inspectors also need the type, location, and effect of a defect.
Multimodal large language models (MLLMs) can describe them in natural language, enabling industrial anomaly question answering (QA)~\cite{gu2024anomalygpt,jiang2025mmad}.
Since a general-purpose MLLM has no prior knowledge of each product, the MMAD benchmark~\cite{jiang2025mmad} pairs each query image with a normal reference image.
Deployment adds two constraints.
First, per-product retraining is costly because inspection can span hundreds of frequently changing products~\cite{huang2022regad,liu2024ucad,tang2024iuf}, and data privacy can make it infeasible~\cite{yao2024resad}.
Second, inspection requires low latency, yet the query and reference images produce thousands of visual tokens that dominate the prompt~\cite{bai2025qwen25vl}.

Existing anomaly QA methods fall into two categories, shown in \Cref{fig:teaser} with numbers from \Cref{tab:main}. First, training-based methods fine-tune the MLLM on synthesized defects~\cite{gu2024anomalygpt}, anomaly instruction sets~\cite{xu2025anomalyov}, or reasoning data through reinforcement learning~\cite{li2026iadr1}.
Some methods also extend the input with anomaly-map embeddings~\cite{gu2024anomalygpt,li2023myriad} or suspicious visual tokens~\cite{xu2025anomalyov}.
Their gains are tied to trained parameters and require retraining whenever products or defect types change.
Second, evidence-augmented methods keep the MLLM frozen and supply external evidence at inference time.
An expert detector built from normal images marks suspicious regions on an image appended to the prompt~\cite{jiang2025mmad,peng2026eagle}.
Other methods retrieve textual domain knowledge~\cite{jiang2025mmad,chen2026reasoniad} and optimize latent reasoning tokens per question~\cite{chen2026reasoniad}.
They avoid retraining but run an expert detector for every query and further extend an input already dominated by visual tokens.

We argue for the opposite approach, which reduces the visual input instead of modifying the model or extending its input.
Even for a defective product, most visual tokens depict normal structure that the reference image already shows, so pruning them shortens the input without retraining.
\begin{figure}[t]
  \centering
  \includegraphics[width=\columnwidth]{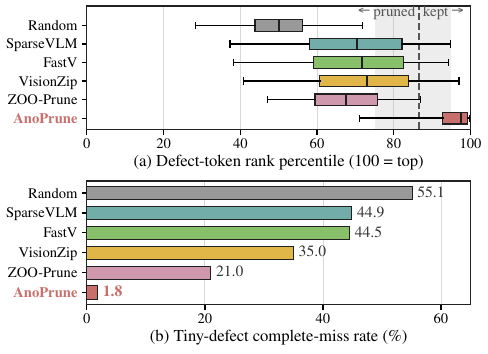}
  \caption{Defect tokens (covering the ground-truth defect) on MMAD with \mbox{Qwen2.5-VL-7B}.
  (a) Per-image median rank of defect tokens by each token selector (100 = top).
  Generic token selectors seldom rank them above the cutoff (dashed: an example budget of $13.4\%$, shaded: budgets of 5--25\%), so most are pruned.
  (b) Share of tiny-defect images ($\leq$1\% of tokens) with no defect token kept.
  Generic selectors often keep none, unlike \ours.}
  \label{fig:keyfinding}
  \vspace{-8pt}
\end{figure}
The core difficulty is that the answer may depend on a few tokens covering a small defect, and their location is unknown before pruning.
Generic pruning methods cannot resolve it because they preserve the dominant content of the image, retaining tokens that are salient~\cite{chen2024fastv,yang2025visionzip}, relevant to the text~\cite{zhang2025sparsevlm}, diverse~\cite{alvar2025divprune}, or influential on the output~\cite{kim2026zooprune}.
On a mostly normal product, this content is normal structure, so they tend to discard the very evidence that anomaly questions require.
\Cref{fig:keyfinding} confirms this: they rank the tokens covering a defect far lower than ranking by deviation from normal features does.

In this paper, we propose \ours, a training-free token pruning method for industrial anomaly QA.
Our key observation is that a token's value for anomaly questions lies not in its prominence but in its deviation from the product's normal appearance.
Like memory-bank anomaly detectors~\cite{roth2022patchcore}, our method keeps the query tokens that deviate most from an offline memory of normal features for each product category, but it builds this memory from the MLLM's own vision encoder rather than a separate backbone.
It also sets an image-adaptive retention ratio, prunes the reference image uniformly, and adds a one-sentence spatial cue stating where the most deviating tokens lie.
Apart from the cue, the memory only decides what to remove and never enters the prompt.
Unlike the methods above, our method needs neither training nor a separate expert model and shortens the input instead of extending it.

On MMAD with Qwen2.5-VL-7B, \ours raises average accuracy from 66.41 to 68.93 with $13.4\%$ of the visual tokens and a $1.64\times$ end-to-end speedup.
Even without the spatial cue, it is the only evaluated selector that exceeds the full input at the same budget.
The cue mainly improves defect localization.
For tiny defects covering at most $1\%$ of the query tokens, our method misses the defect entirely on only $1.8\%$ of images, against $21.0\%$ for the strongest generic method (\Cref{fig:keyfinding}).
The gains hold on four MLLMs from two model families.

Our contributions are as follows.
\begin{itemize}
  \item We reframe industrial anomaly QA as input reduction, removing visual tokens that merely depict normal structure instead of retraining the model or extending its input.
  \item We propose \ours, a training-free method that selects query tokens by their deviation from an offline memory of normal features rather than by their prominence.
  \item On MMAD, \ours outperforms the full input with $13.4\%$ of its visual tokens and retains far more defect evidence than existing pruning methods at the same budget, especially for small defects.
\end{itemize}

\section{Related Work}
\label{sec:related}

\begin{figure*}[t]
  \centering
  \includegraphics[width=0.989\textwidth]{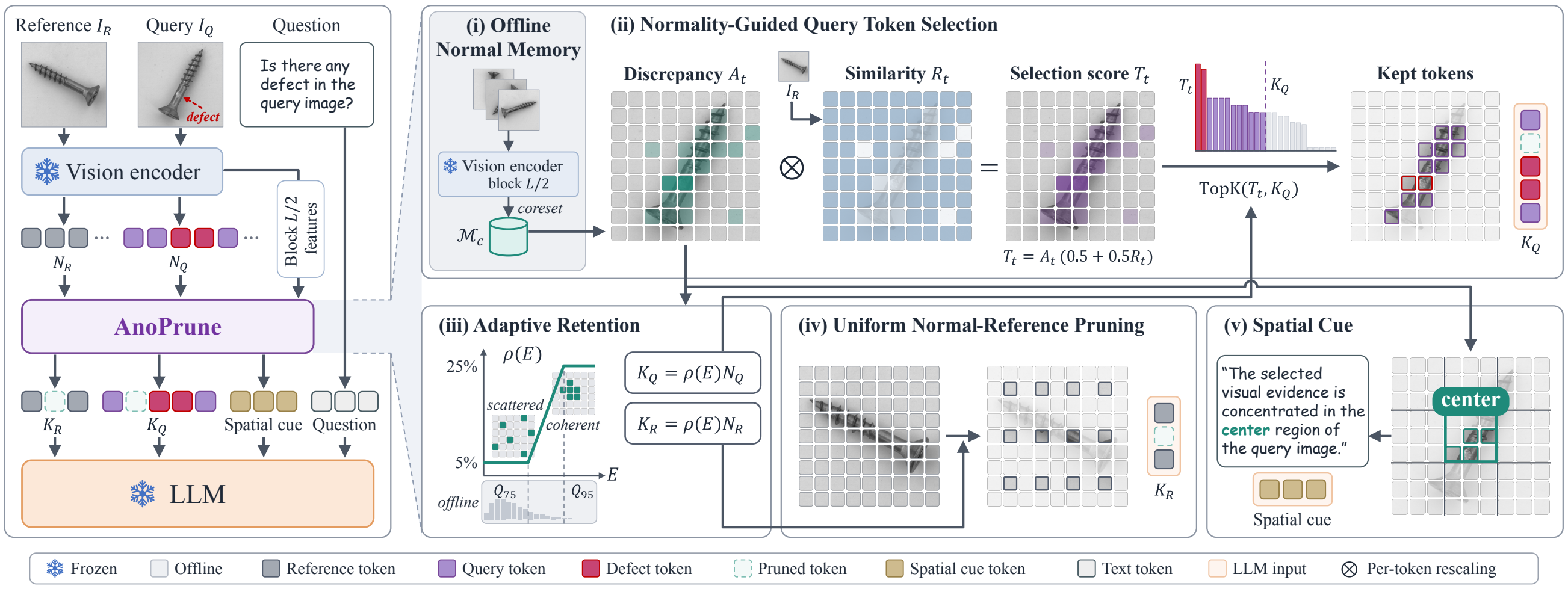}
  \caption{Overview of \ours.
  (i)~Offline, a normal memory $\mathcal{M}_c$ is built from normal images with block $L/2$ of the $L$-block vision encoder.
  (ii)~Online, each query token is scored by its discrepancy $A_t$ from $\mathcal{M}_c$, rescaled ($\otimes$) by $0.5+0.5R_t$ from its similarity $R_t$ to the reference image, and the top-$K_Q$ tokens by selection score $T_t$ are kept, as in \Cref{eq:score}.
  (iii)~The spatial coherence $E$ of the discrepancy map, relative to normal images, sets the retention ratio $\rho(E)$ for $K_Q$ and $K_R$.
  (iv)~The reference image keeps $K_R$ tokens on a uniform grid.
  (v)~A spatial cue locating the most deviating tokens is added to the question. Red denotes the ground-truth defect (illustration only).}
  \label{fig:overview}
  \vspace{-8pt}
\end{figure*}

\subsection{Industrial Anomaly Detection and QA}
\label{sec:related-iad}
Unsupervised industrial anomaly detection defines a defect by its departure from the normal appearance of each product~\cite{bergmann2019mvtec}.
Full-shot detectors model this appearance per patch with Gaussian statistics~\cite{defard2021padim} or a coreset memory of normal features~\cite{roth2022patchcore}.
Few-shot detectors use a few normal references~\cite{jeong2023winclip,damm2025anomalydino,gu2025univad}, and MuSc infers normality from unlabeled test images~\cite{li2024musc}.
They output scores or maps rather than explanations, but we share their normality-based definition of a defect.

MLLM-based anomaly QA~\cite{jiang2025mmad} also needs a comparison with normal appearance, and methods differ in how they provide it.
Training-based methods learn it from synthesized defects~\cite{gu2024anomalygpt}, an anomaly instruction set~\cite{xu2025anomalyov}, or chain-of-thought data with reinforcement learning~\cite{li2026iadr1,zeng2025lriad}.
Evidence-augmented methods keep the MLLM frozen and import it from a detector run for every query, as a marked image~\cite{jiang2025mmad} or with attention guidance~\cite{peng2026eagle}.
Myriad adds trained adaptation modules to such expert guidance~\cite{li2023myriad}.
Others retrieve textual product descriptions~\cite{jiang2025mmad,chen2026reasoniad} and optimize latent reasoning at test time~\cite{chen2026reasoniad}.
All of them add normality to the MLLM, through its parameters or its input.
We instead rest on the premise that a frozen MLLM can already use defect evidence once that evidence is not buried among thousands of normal tokens (\Cref{sec:exp-pruning}).
We therefore use normal images as a standard for deciding what to remove rather than as knowledge to add.

\subsection{Visual Token Reduction}
\label{sec:related-compression}
Generic token reduction shortens the visual input of MLLMs based on the input alone.
Merging fuses similar tokens, first in vision transformers~\cite{bolya2023tome} and then in MLLMs~\cite{shang2025prumerge,yang2025visionzip,zhong2025aim}.
Pruning reads importance from attention in the language model~\cite{chen2024fastv,xing2025pyramiddrop} or the vision encoder~\cite{yang2025visionzip,zhang2025vispruner}, relevance to the text~\cite{zhang2025sparsevlm}, diversity~\cite{alvar2025divprune}, or output sensitivity~\cite{kim2026zooprune}.
These criteria keep accuracy on general benchmarks~\cite{yang2025visionzip,zhang2025vispruner,zhong2025aim} but can discard a region that the answer depends on~\cite{endo2025feather}, because they read a token's importance from the input itself.
This fails for anomalies, because a defect is defined by its departure from normal appearance rather than by how much it stands out, so its tokens can look unremarkable to such criteria (\Cref{fig:keyfinding}).

Anomaly-aware methods either learn which tokens to keep or rely on cues within the input.
VMAD learns a token compression projector~\cite{vmad}, and Anomaly-OV trains an expert that selects suspicious tokens but appends them to the full input~\cite{xu2025anomalyov}.
Input-based methods use attention and feature magnitude in S$^3$AD~\cite{s3ad}, and frame differences~\cite{vagpt2025}, reverse attention~\cite{lavida2026}, or cross-frame matching~\cite{esom} in video anomaly MLLMs.
KeepAD~\cite{keepad} is closest to ours: it also prunes tokens to preserve small defects under an image-adaptive token budget, but it is a trained detector that outputs anomaly scores, learning prototypes and token routers from labeled anomalies of other categories.
Learned selectors encode what anomalies look like, yet anomalies are open-ended.
Input-based cues judge tokens within the input or against an adjacent frame, without a model of normal appearance.
\ours relies only on what normal looks like, which each product specifies through its own normal images, so a new product needs a new memory rather than retraining.

\section{Method}
\label{sec:method}

\ours shortens the visual input of a frozen MLLM while keeping the evidence a question depends on: a query token is kept when its feature deviates from an offline memory of normal features (\Cref{fig:overview}).
\Cref{sec:method-setting} defines the setting, \Cref{sec:method-memory} builds the normal memory, \Cref{sec:method-selection} introduces the selection, which is the core of the method, and \Cref{sec:method-support} describes three supporting designs.

\subsection{Problem Setting}
\label{sec:method-setting}

Given a query image $I_Q$, one normal reference image $I_R$ of the same product category, and a multiple-choice question, a frozen MLLM answers with an option letter.
Its vision encoder divides each image into patches, and each visual token passed to the language model covers one patch or a group of adjacent patches, depending on the architecture.
We write $N_Q$ and $N_R$ for the numbers of query and reference tokens, and $\mathcal{P}(t)$ for the set of patches covered by token $t$.
Our method decides which $K_Q$ of the $N_Q$ query tokens and which $K_R$ of the $N_R$ reference tokens the language model receives.
$K_Q$ and $K_R$ are the token budgets, and all text tokens are kept.

Pruning acts once, after the vision encoder and before the language model, and removes the other visual tokens from the input sequence.
We neither create new tokens nor combine the kept ones, and the kept tokens keep their original order and position indices.
Our method is training-free: no parameter of the MLLM is updated and no pruning module is learned.
It needs only normal images of each product, which are far easier to collect than defective ones.
These images are used once offline to build the normal memory and to calibrate the retention ratio (\Cref{sec:method-memory,sec:method-retention}).

\subsection{Offline Normal Memory}
\label{sec:method-memory}

A defect is defined by how far it departs from normal appearance.
Finding the query tokens that overlap a defect therefore requires a standard for what normal looks like.
The reference image in the prompt offers such a standard, but it shows a single normal instance.
Normal products of the same category still differ in pose and appearance, so a normal query patch may find no close match among its patches.
We therefore build the standard from many normal images, in the spirit of memory-bank anomaly detection~\cite{roth2022patchcore}.
For each product category $c$, we pass all normal training images through the frozen vision encoder.
From the block at half the encoder depth, we collect their patch features and normalize them to unit length.
A greedy coreset~\cite{sener2018coreset,roth2022patchcore} keeps $10\%$ of these features as the normal memory $\mathcal{M}_c$.
The memory is built to cover the normal variation, so a normal patch tends to find a close match while a defect patch does not.
It is used only for selection and is never added to the language model's input.
\Cref{tab:components} compares this memory with the single reference image.

We use this intermediate block rather than the encoder output for two reasons.
First, encoder features progress from low-level patterns to objects and concepts with depth~\cite{ghiasi2022vits}, so intermediate features suit comparing local structure with normal images, as in memory-bank detectors~\cite{roth2022patchcore}.
Second, an MLLM's encoder is trained to align with language~\cite{bai2025qwen25vl}, which makes its neurons respond to semantic concepts rather than visual features~\cite{ghiasi2022vits}.
Intermediate layers serve fine-grained tasks better~\cite{bolya2025perception,chen2025shallower}.

\subsection{Normality-Guided Query Token Selection}
\label{sec:method-selection}

With the normal memory as the standard, we rank the query tokens by how far they depart from it.
Let $q_i$ be the feature of query patch $i$, taken from the same intermediate block as the memory.
Its discrepancy from the normal memory is
\begin{equation}
  a_i = 1 - \max_{m\in\mathcal{M}_c}\cos(q_i, m),
  \label{eq:patch}
\end{equation}
and a token takes the maximum over the patches it covers, $A_t=\max_{i\in\mathcal{P}(t)}a_i$, so that a defect in a single patch still raises its token's discrepancy.
A high discrepancy does not confirm a defect, since normal variation absent from the memory can also raise it.

Each query token is scored by its discrepancy, rescaled by a bounded similarity weight, and the highest-scoring tokens are kept:
\begin{equation}
  \begin{aligned}
    T_t &= A_t\,\bigl(0.5 + 0.5\,R_t\bigr),\\
    \mathcal{S}_Q &= \operatorname{TopK}_{t\in\{1,\dots,N_Q\}}\bigl(T_t,\, K_Q\bigr).
  \end{aligned}
  \label{eq:score}
\end{equation}
The weight uses the similarity of each query patch to the reference image in the prompt, $s_i=\max_j\cos(q_i,f_j)$, where $f_j$ is the feature of reference patch $j$ from the same block, and $R_t=\max_{i\in\mathcal{P}(t)}s_i$.
Here $\mathcal{S}_Q$ is the set of the $K_Q$ query tokens with the highest scores, and the budget $K_Q$ is set per image in \Cref{sec:method-retention}.

The discrepancy $A_t$ remains the primary criterion, so a token without discrepancy scores zero however much it resembles the reference image.
Among tokens with similar discrepancy, the weight $0.5+0.5R_t$ favors those resembling the normal reference image.
In practice it changes about a fifth of the kept tokens and raises accuracy slightly (\Cref{tab:components}).
The displaced tokens are often edge-rich, and their discrepancy need not indicate a defect.

Computing $A_t$ and $R_t$ reuses features that the encoder already produces for the MLLM, so the selection adds a nearest-neighbor search against the memory but no extra encoder pass.
\Cref{sec:exp-pruning} compares this rule with generic token selectors at the same budget, and \Cref{sec:exp-ablation} isolates the contribution of each term.

\subsection{Supporting Input Construction}
\label{sec:method-support}
\begin{table*}[t]
  \centering
  \caption{Accuracy (\%) and efficiency on MMAD with Qwen2.5-VL-7B.
  Speedup is the E2E time of the full input in the same block divided by that of the row, and bold marks the best Qwen2.5-VL-7B result in each block.
  Disc., Cls., Loc., Desc., and Ana.: anomaly discrimination and defect classification, localization, description, and analysis.}
  \label{tab:main}
  \footnotesize
  \setlength{\tabcolsep}{3pt}
  \sbox0{%
  \begin{tabular}{@{}l l r@{\hspace{6pt}}c c c c c c@{\hspace{6pt}}r r r r@{}}
    \toprule
    \multirow{2}{*}[-1.6pt]{\textbf{Type}} & \multirow{2}{*}[-1.6pt]{\textbf{Method}} & \multirow{2}{*}[-2.2pt]{\shortstack[r]{\textbf{Visual}\\[1pt]\textbf{tokens}}} & \multirow{2}{*}[-1.6pt]{\textbf{Disc.$\uparrow$}} & \multirow{2}{*}[-1.6pt]{\textbf{Cls.$\uparrow$}} & \multirow{2}{*}[-1.6pt]{\textbf{Loc.$\uparrow$}} & \multirow{2}{*}[-1.6pt]{\textbf{Desc.$\uparrow$}} & \multirow{2}{*}[-1.6pt]{\textbf{Ana.$\uparrow$}} & \multirow{2}{*}[-1.6pt]{\textbf{Avg$\uparrow$}} & \multicolumn{2}{c}{\textbf{Latency (ms)}} & \multirow{2}{*}[-1.6pt]{\textbf{Speedup$\uparrow$}} & \multirow{2}{*}[-1.6pt]{\textbf{FLOPs (T)$\downarrow$}} \\[-1.5pt]
    \cmidrule[0.2pt](lr){10-11}
    & & & & & & & & & \textbf{Prefill$\downarrow$} & \textbf{E2E$\downarrow$} & & \\
    \midrule
    Random & Random chance & -- & 50.00 & 25.00 & 25.00 & 25.00 & 25.00 & 30.00 & -- & -- & -- & -- \\
    \midrule
    \multicolumn{13}{@{}l}{\textit{Without domain knowledge}} \\
    & GPT-4o$^\dagger$           & -- & 68.63 & 65.80 & 55.62 & 73.21 & 83.41 & 69.33 & -- & -- & -- & -- \\
    & GPT-4o-mini$^\dagger$      & -- & 64.33 & 48.58 & 38.75 & 63.68 & 80.40 & 59.15 & -- & -- & -- & -- \\
    & Gemini-1.5-flash$^\dagger$ & -- & 58.58 & 54.70 & 49.10 & 66.53 & 82.24 & 62.23 & -- & -- & -- & -- \\
    \multirow{-4}{*}{Closed} & Gemini-1.5-pro$^\dagger$ & -- & 68.63 & 60.12 & 58.56 & 70.38 & 82.46 & 68.03 & -- & -- & -- & -- \\
    \midrule
    \multirow{6}{*}{Open}
      & Full input                          & 2,432 & 71.41 & \textbf{56.51} & 61.31 & 64.45 & 78.40 & 66.41 & 404 & 690 & 1.00$\times$ & 48.8 \\
      & + Spatial cue                       & 2,432 & 70.67 & 55.94 & 69.17 & 65.11 & 78.63 & 67.90 & 393 & 713 & 0.97$\times$ & 52.2 \\
      & + MMAD PatchCore-BBox~\cite{jiang2025mmad} & 2,714 & 70.31 & 56.05 & 66.75 & 65.44 & 77.05 & 67.12 & 446 & 2,721 & 0.25$\times$ & 55.9 \\
      & + EAGLE~\cite{peng2026eagle}        & 3,195 & \textbf{75.07} & 56.36 & 63.63 & 63.40 & 77.40 & 67.17 & 1,217 & 1,728 & 0.40$\times$ & 73.8 \\
      & \textbf{\ours} w/o spatial cue                & 327 & 72.97 & 56.42 & 61.26 & 65.56 & \textbf{80.44} & 67.33 & \textbf{89} & \textbf{422} & \textbf{1.64$\times$} & \textbf{23.1} \\
      & \textbf{\ours}                                & 327 & 72.47 & 55.55 & \textbf{70.75} & \textbf{65.82} & 80.07 & \textbf{68.93} & 90 & \textbf{422} & \textbf{1.64$\times$} & 23.3 \\
    \midrule
    \multicolumn{13}{@{}l}{\textit{With domain knowledge}} \\
    \multirow{5}{*}{Open}
      & Full input                          & 2,432 & 70.01 & 67.46 & 61.06 & 72.68 & 81.73 & 70.59 & 493 & 779 & 1.00$\times$ & 57.1 \\
      & + Spatial cue                       & 2,432 & 70.47 & 67.85 & 69.15 & 72.70 & 82.56 & \textbf{72.54} & 497 & 826 & 0.94$\times$ & 61.3 \\
      & Reason-IAD$^\dagger$~\cite{chen2026reasoniad} & -- & \textbf{70.74} & 67.97 & 60.82 & 72.78 & 82.62 & 70.99 & -- & -- & -- & -- \\
      & \textbf{\ours} w/o spatial cue                & 327 & 69.49 & \textbf{68.62} & 60.62 & \textbf{72.84} & \textbf{83.37} & 70.99 & \textbf{177} & \textbf{498} & \textbf{1.56$\times$} & \textbf{31.3} \\
      & \textbf{\ours}                                & 327 & 68.62 & 67.72 & \textbf{69.28} & 72.79 & 83.33 & 72.35 & 178 & 499 & \textbf{1.56$\times$} & 31.5 \\
    \bottomrule
  \end{tabular}}%
  \ifdim\wd0>\textwidth\resizebox{\textwidth}{!}{\usebox0}\else\usebox0\fi
  \\[3pt]
  \parbox{0.95\textwidth}{\footnotesize $^\dagger$Reported by MMAD~\cite{jiang2025mmad} (closed models) or by their authors (Reason-IAD~\cite{chen2026reasoniad}).
  We run the other open models with the same prompts and scoring.
  The + Spatial cue rows give the full input the same cue sentence as \ours, which requires computing the discrepancy map.}
\end{table*}

The selection rule decides which query tokens to keep.
The three designs below decide how many tokens to keep, how to prune the reference image, and how to convey where the most deviating tokens lie.
The first two serve efficiency.

\noindent\textbf{Adaptive retention.}
\label{sec:method-retention}
A fixed retention ratio keeps the same share of tokens for every input, although an input with a small defect or none needs only a few tokens and an extended defect needs more.
We therefore set the ratio per image from the spatial structure of the discrepancy map that the selection already computes.
On the patch-level discrepancy map $a=\{a_i\}$ we compute Moran's $I$~\cite{moran1950notes}, written $\mathcal{I}(a)$, with binary weights $w_{ij}=1$ for the eight neighbors of each patch and $w_{ij}=0$ otherwise,
\begin{gather}
  \mathcal{I}(a) = \frac{n}{\sum_{i,j} w_{ij}}\cdot
         \frac{\sum_{i,j} w_{ij}\,(a_i-\bar a)(a_j-\bar a)}{\sum_i (a_i-\bar a)^2},
  \label{eq:moran}\\
  E = \operatorname{clip}\bigl(\mathcal{I}(a), 0, 1\bigr),
  \label{eq:coherence}
\end{gather}
where $n$ is the number of patches and $\bar a$ their mean discrepancy.
$E$ is close to $1$ when neighboring patches have similar discrepancies, for example when high discrepancies form one coherent region, and close to $0$ when they are scattered.
The retention ratio rises linearly from $5\%$ to $25\%$ between the two normal-image anchors,
\begin{gather}
  \rho(E) = \rho_{\min} + (\rho_{\max}-\rho_{\min})\,
            \operatorname{clip}\!\Bigl(\tfrac{E-Q_{75}}{Q_{95}-Q_{75}}, 0, 1\Bigr),
  \label{eq:retention}\\
  \begin{aligned}
    K_Q &= \operatorname{round}\bigl(\rho(E)\,N_Q\bigr),\\
    K_R &= \operatorname{round}\bigl(\rho(E)\,N_R\bigr),
  \end{aligned}
  \label{eq:budget}
\end{gather}
with $\rho_{\min}=5\%$ and $\rho_{\max}=25\%$.
The anchors $Q_{75}$ and $Q_{95}$ are the 75th and 95th percentiles of $E$ over normal training images, each processed as a query image.
A query image thus keeps $5\%$ of its tokens when $E\le Q_{75}$ and $25\%$ when $E\ge Q_{95}$.
Because these images also built the memory, their discrepancies ignore memory entries with cosine similarity above $0.9995$, so that no patch is matched to itself.
Coherence is correlated with defect area but does not estimate it, so normal images with coherent deviations also keep more tokens.
\Cref{sec:exp-adaptive} compares adaptive retention with fixed retention ratios.

\noindent\textbf{Uniform normal-reference pruning.}
\label{sec:method-reference}
Pruning only the query image would leave the reference image, about half of the visual tokens, in full.
We therefore prune the reference image at the same ratio $\rho(E)$, so that neither image in the comparison is compressed more than the other.
Its tokens are chosen without discrepancy scores, because the reference image shows a normal product and serves as a coarse template of the whole product.
We keep the $K_R$ tokens at the centers of a $g_h{\times}g_w$ grid laid over the $H{\times}W$ token grid, with $g_h=\operatorname{round}(\sqrt{K_R H/W})$ and $g_w=\lceil K_R/g_h\rceil$, and drop surplus cells at a uniform stride so that exactly $K_R$ tokens remain.
The rule is deterministic and adds no parameter.

\noindent\textbf{Spatial cue.}
\label{sec:method-cue}
Because pruning conveys where the evidence lies only through the positions of the kept tokens, we state where the most deviating tokens lie in one sentence.
Among the $5\%$ of query tokens with the highest discrepancy $A_t$, we find the cell of a $3{\times}3$ image partition that contains the most, and insert ``\texttt{The selected visual evidence is concentrated in the \{cell\} region of the query image.}'' between the query image and the question.
The sentence is added to every question, reuses the discrepancy map of the selection, uses no ground-truth location, and adds about $16$ text tokens.

\begin{table*}[t]
  \centering
  \newcommand{\tabdelta}[1]{\,{\scriptsize(#1)}}
  \caption{Accuracy (\%) and efficiency with four frozen backbones from Qwen2.5-VL~\cite{bai2025qwen25vl} and InternVL3~\cite{zhu2025internvl3} on MMAD.
  Only the normal memory and the two anchors are rebuilt for each backbone, and parentheses give the difference from the full input of the same backbone.
  Speedup is the E2E time of that full input divided by that of the row.}
  \label{tab:backbones}
  \vspace{-6pt}
  \footnotesize
  \setlength{\tabcolsep}{2.0pt}
  \sbox0{%
  \begin{tabular}{@{}l l r c c c c c c r r r r@{}}
    \toprule
    \multirow{2}{*}[-1.6pt]{\textbf{Backbone}} & \multirow{2}{*}[-1.6pt]{\textbf{Input}} & \multirow{2}{*}[-2.2pt]{\shortstack[r]{\textbf{Visual}\\[1pt]\textbf{tokens}}} & \multirow{2}{*}[-1.6pt]{\textbf{Disc.$\uparrow$}} & \multirow{2}{*}[-1.6pt]{\textbf{Cls.$\uparrow$}} & \multirow{2}{*}[-1.6pt]{\textbf{Loc.$\uparrow$}} & \multirow{2}{*}[-1.6pt]{\textbf{Desc.$\uparrow$}} & \multirow{2}{*}[-1.6pt]{\textbf{Ana.$\uparrow$}} & \multirow{2}{*}[-1.6pt]{\textbf{Avg$\uparrow$}} & \multicolumn{2}{c}{\textbf{Latency (ms)}} & \multirow{2}{*}[-1.6pt]{\textbf{Speedup$\uparrow$}} & \multirow{2}{*}[-1.6pt]{\textbf{FLOPs (T)$\downarrow$}} \\[-1.5pt]
    \cmidrule[0.2pt](lr){10-11}
    & & & & & & & & & \textbf{Prefill$\downarrow$} & \textbf{E2E$\downarrow$} & & \\
    \midrule
    \multirow{2}{*}{Qwen2.5-VL-7B}
      & Full input & 2,432 &71.41 & 56.51 & 61.31 & 64.45 & 78.40 & 66.41 & 404 & 690 & 1.00$\times$ & 48.8 \\
      & \textbf{\ours}       & 327   &72.47\tabdelta{+1.06} & 55.55\tabdelta{$-$0.96} & 70.75\tabdelta{+9.44} & 65.82\tabdelta{+1.37} & 80.07\tabdelta{+1.67} & 68.93\tabdelta{+2.52} & 90 & 422 & 1.64$\times$ & 23.3 \\
    \midrule
    \multirow{2}{*}{Qwen2.5-VL-3B}
      & Full input & 2,432 &62.61 & 47.52 & 54.01 & 67.06 & 80.71 & 62.38 & 199 & 526 & 1.00$\times$ & 29.0 \\
      & \textbf{\ours}       & 334   &61.98\tabdelta{$-$0.63} & 48.32\tabdelta{+0.80} & 63.12\tabdelta{+9.11} & 68.91\tabdelta{+1.85} & 82.31\tabdelta{+1.60} & 64.93\tabdelta{+2.55} & 46 & 421 & 1.25$\times$ & 19.9 \\
    \midrule
    \multirow{2}{*}{InternVL3-8B}
      & Full input & 4,843 &65.22 & 54.76 & 53.98 & 68.72 & 80.90 & 64.72 & 832 & 1,036 & 1.00$\times$ & 88.8 \\
      & \textbf{\ours}       & 781   &66.70\tabdelta{+1.48} & 55.59\tabdelta{+0.83} & 62.61\tabdelta{+8.63} & 69.34\tabdelta{+0.62} & 81.35\tabdelta{+0.45} & 67.12\tabdelta{+2.40} & 160 & 470 & 2.20$\times$ & 35.9 \\
    \midrule
    \multirow{2}{*}{InternVL3-2B}
      & Full input & 4,843 &57.21 & 40.36 & 46.75 & 62.32 & 76.30 & 56.59 & 203 & 402 & 1.00$\times$ & 30.7 \\
      & \textbf{\ours}       & 769   &61.90\tabdelta{+4.69} & 43.18\tabdelta{+2.82} & 59.50\tabdelta{+12.75} & 63.10\tabdelta{+0.78} & 79.32\tabdelta{+3.02} & 61.40\tabdelta{+4.81} & 52 & 325 & 1.24$\times$ & 22.9 \\
    \bottomrule
  \end{tabular}}%
  \ifdim\wd0>\textwidth\resizebox{\textwidth}{!}{\usebox0}\else\usebox0\fi
  \vspace{-6pt}
\end{table*}

\begin{figure*}[t]
  \centering
  \includegraphics[width=\textwidth]{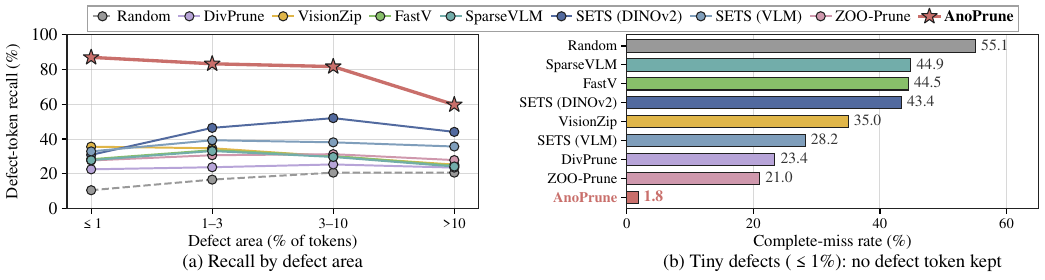}
  \caption{Defect tokens kept by each selector at the same budget ($13.4\%$ of the tokens on average) on MMAD with \mbox{Qwen2.5-VL-7B}: (a) recall by defect area and (b) complete-miss rate on tiny defects (\Cref{sec:exp-setup}).
  SETS (DINOv2) and SETS (VLM) compute SETS on DINOv2 and on the MLLM's features.}
  \label{fig:size}
  \vspace{-12pt}
\end{figure*}
\section{Experiments}
\label{sec:exp}

\subsection{Experimental Setup}
\label{sec:exp-setup}

MMAD~\cite{jiang2025mmad} poses multiple-choice questions on images from MVTec AD~\cite{bergmann2019mvtec}, VisA~\cite{zou2022visa}, MVTec LOCO~\cite{bergmann2022loco}, and GoodsAD~\cite{goodsad2024}.
We use its five defect-centered tasks: anomaly discrimination and defect classification, localization, description, and analysis.
We leave out MMAD's object classification and object analysis tasks because they test general object understanding rather than anomaly understanding, following MoXpert~\cite{chen2026moxpert}.
We follow MMAD's standard 1-shot setting, in which each query image comes with one normal reference image of its category.
Our normal memories and anchors use only the normal training images, and no test image, mask, question, or answer.
The backbone is Qwen2.5-VL-7B~\cite{bai2025qwen25vl} unless stated otherwise.

Accuracy follows MMAD's evaluation code: each task is scored per source dataset, anomaly discrimination as the mean of normal and anomalous accuracy, and the four datasets are averaged.
Avg is the mean of the five tasks.
Recall is the share of defect-overlapping tokens kept, and a complete miss means none is kept.
A defect's area is the share of the query tokens that it overlaps, and tiny defects overlap at most $1\%$ of them.
Cost is measured on 200 test images on one RTX A6000.
End-to-end (E2E) time runs from the preprocessed images to the answer logits, including the vision encoder, any expert, our evidence computation, and the language-model prefill.
We report its median.

\subsection{Accuracy and Efficiency}
\label{sec:exp-main}

\begin{table*}[t]
  \centering
  \caption{Comparison of token selectors at the same budget on MMAD with Qwen2.5-VL-7B, without the spatial cue.
  Adaptive 13.4\% and 18.4\% use the ranges 5--25\% and 10--30\%, and recall and tiny miss (\Cref{sec:exp-setup}) are measured at adaptive 13.4\% on anomalous images.}
  \label{tab:pruning}
  \vspace{-6pt}
  \footnotesize
  \setlength{\tabcolsep}{4.5pt}
  \begin{tabular}{@{}l l c c c c c c c c@{}}
    \toprule
    \multirow{3}{*}[-4.8pt]{\textbf{Category}} & \multirow{3}{*}[-4.8pt]{\textbf{Selector}} & \multicolumn{6}{c}{\textbf{Avg$\uparrow$ at retention ratio}} & \multicolumn{2}{c}{\textbf{Defect evidence}} \\
    \cmidrule(lr){3-8}\cmidrule(l){9-10}
    & & \multicolumn{4}{c}{\textbf{Fixed ratio}} & \multicolumn{2}{c}{\textbf{Adaptive (mean)}} & \multirow{2}{*}[-2.4pt]{\textbf{Recall (\%)$\uparrow$}} & \multirow{2}{*}[-2.4pt]{\textbf{Tiny miss (\%)$\downarrow$}} \\
    \cmidrule(lr){3-6}\cmidrule(lr){7-8}
    & & 10\% & 13.4\% & 18.4\% & 25\% & 13.4\% & 18.4\% & & \\
    \midrule
    No pruning   & Full input                            & \multicolumn{6}{c}{66.41} & & \\
    \midrule
    Simple      & Random                                & 57.01 & 58.70 & 60.27 & 61.71 & 59.01 & 60.36 & 15.7 & 55.1 \\
                                  & Uniform grid                          & 57.47 & 59.19 & 61.09 & 62.34 & 59.78 & 61.07 & 15.8 & 48.6 \\
                                  & Token norm                            & 58.96 & 60.44 & 61.97 & 63.35 & 60.49 & 62.13 & 28.5 & 37.1 \\
    \midrule
    Attention    & FastV~\cite{chen2024fastv}            & 57.59 & 59.47 & 61.52 & 62.95 & 60.29 & 61.89 & 29.7 & 44.5 \\
                                  & VisionZip~\cite{yang2025visionzip}    & 58.61 & 59.89 & 61.68 & 63.17 & 60.84 & 62.27 & 32.8 & 35.0 \\
    Text-aware                    & SparseVLM~\cite{zhang2025sparsevlm}   & 56.97 & 58.67 & 60.81 & 62.01 & 59.66 & 61.27 & 29.2 & 44.9 \\
    Diversity                     & DivPrune~\cite{alvar2025divprune}     & 61.03 & 62.27 & 63.01 & 63.85 & 62.08 & 63.26 & 23.7 & 23.4 \\
    Sensitivity                   & ZOO-Prune~\cite{kim2026zooprune}      & 61.51 & 62.78 & 63.62 & 64.57 & 62.67 & 63.78 & 29.3 & 21.0 \\
    \midrule
    Anomaly-aware & LAVIDA~\cite{lavida2026}      & 52.04 & 52.71 & 54.44 & 55.33 & 54.06 & 55.03 & --$^\ddagger$ & --$^\ddagger$ \\
                                  & SETS (DINOv2)~\cite{vagpt2025}        & 61.06 & 62.69 & 63.99 & 65.21 & 62.54 & 64.12 & 41.3 & 43.4 \\
                                  & SETS (VLM)~\cite{vagpt2025}           & 61.62 & 63.14 & 63.66 & 64.88 & 62.99 & 63.91 & 36.1 & 28.2 \\
    \midrule
    Normality-guided              & \textbf{\ours}                         & \textbf{66.96} & \textbf{66.98} & \textbf{67.21} & \textbf{67.39} & \textbf{67.33} & \textbf{67.45} & \textbf{81.4} & \textbf{1.8} \\
    \bottomrule
  \end{tabular}
  \\[3pt]
  \parbox{0.95\textwidth}{\footnotesize $^\ddagger$LAVIDA merges the dropped tokens into the kept ones, so position-based recall does not measure what it retains.}
  \vspace{-6pt}
\end{table*}

To test whether the complete method answers at least as accurately as the full input at a lower cost, \Cref{tab:main} compares it with the full input and with two evidence-augmented systems.
These systems, MMAD PatchCore-BBox~\cite{jiang2025mmad} and EAGLE~\cite{peng2026eagle} (official implementation), add evidence from PatchCore~\cite{roth2022patchcore} experts built from the same normal training images.
With $13.4\%$ of the visual tokens, our method raises Avg from 66.41 to 68.93 and runs $1.64\times$ faster end to end.
The gain does not come from the spatial cue alone: pruning without the cue already exceeds the full input, and the full input given the same cue reaches only 67.90.
Because pruning acts after the vision encoder, the speedup comes from the prefill, which drops from 404 to 90~ms, while our discrepancy computation and selection add 33~ms.
As complete systems with their own experts and inputs, the evidence-augmented systems lengthen the input and run slower than the full input, and although EAGLE reaches the highest anomaly discrimination, our method is higher on Avg.
With MMAD's domain knowledge in both inputs, our method is comparable to the full input when both use the cue or both omit it, and runs $1.56\times$ faster.

\label{sec:exp-backbones}
\Cref{tab:backbones} applies the method unchanged to Qwen2.5-VL-3B and two InternVL3 models with a different vision encoder, rebuilding only the normal memory and the two anchors.
Avg improves on all four backbones with fewer visual tokens, lower latency, and fewer FLOPs.

\subsection{Selection Criteria at the Same Budget}
\label{sec:exp-pruning}

\begin{figure}[t]
  \centering
  \includegraphics[width=\columnwidth]{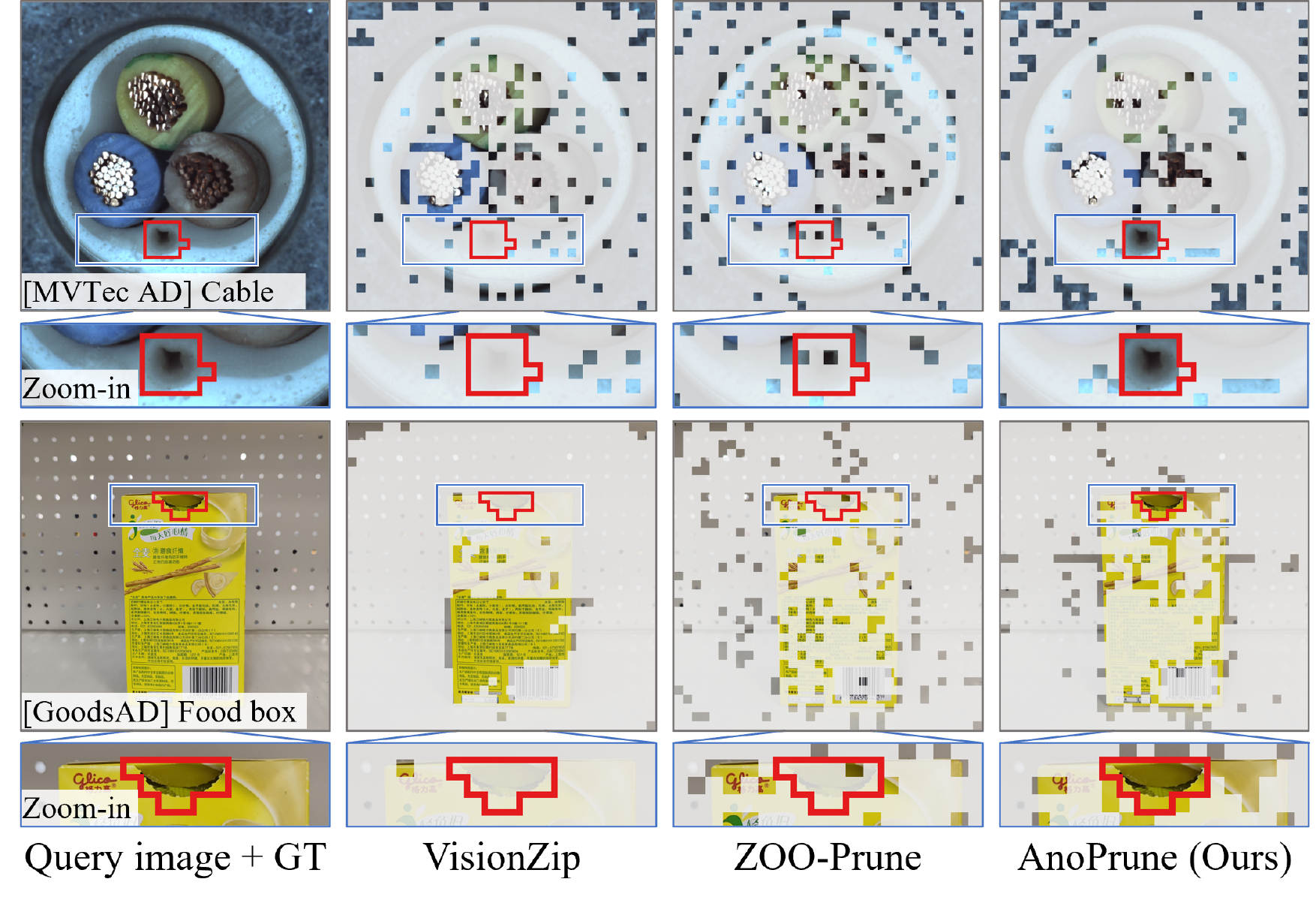}
  \caption{Tokens kept at the same budget, a fixed ratio of $13.4\%$ (\Cref{tab:pruning}), on MMAD with \mbox{Qwen2.5-VL-7B}, with the ground-truth defect outlined in red.
  The examples are chosen where VisionZip and ZOO-Prune keep almost no defect token.}
  \label{fig:qual}
  \vspace{-12pt}
\end{figure}

To test whether the gain comes from the selection rule itself, \Cref{tab:pruning} keeps the same number of tokens per image and the same reference pruning, and changes only which query tokens are chosen.
Besides generic selectors, three of which simply keep random, evenly spaced, or largest-norm tokens, it includes the selection modules of two video anomaly MLLMs adapted to still images, LAVIDA~\cite{lavida2026} and the spatial effective token selection (SETS) of VA-GPT~\cite{vagpt2025}.
We use only their selection modules, without the training of the original systems, and SETS takes the normal reference image in place of the previous frame.
VisionZip keeps only its dominant tokens, and Random is averaged over five seeds.
At every retention ratio, only normality-guided selection exceeds the full input.
The evidence columns suggest why: our selection keeps $81.4\%$ of the defect-overlapping tokens, while the other selectors keep fewer than half.
Generic criteria preserve the dominant content of the image, which on a mostly normal product rarely includes the defect.

\label{sec:exp-size}

\begin{table}[t]
  \centering
  \newcommand{\tabdelta}[1]{\,{\scriptsize(#1)}}
  \caption{Token removal on anomalous MMAD images with \mbox{Qwen2.5-VL-7B}.
  Values are Avg, the mean accuracy over the five tasks, after removing no tokens, the defect tokens, or as many random non-defect tokens from each input.
  \ours uses no spatial cue.
  Parentheses give the difference from None in the same row.}
  \label{tab:occlusion}
  \vspace{-6pt}
  \footnotesize
  \setlength{\tabcolsep}{5.5pt}
  \sbox0{%
  \begin{tabular}{@{}l ccc@{}}
    \toprule
    \textbf{Input} & \textbf{None} & \textbf{Defect tokens} & \textbf{Non-defect tokens} \\
    \midrule
    Full input & 65.52 & 51.56\tabdelta{$-$13.96} & 65.61\tabdelta{+0.09} \\
    \textbf{\ours}      & 66.09 & 52.78\tabdelta{$-$13.31} & 66.15\tabdelta{+0.06} \\
    \bottomrule
  \end{tabular}}%
  \ifdim\wd0>\columnwidth\resizebox{\columnwidth}{!}{\usebox0}\else\usebox0\fi
  \vspace{-6pt}
\end{table}

This advantage is largest for small defects (\Cref{fig:size}): for defects that overlap at most $1\%$ of the query tokens, our selection misses the defect entirely on $1.8\%$ of the images, against $21.0\%$ for ZOO-Prune, the strongest generic selector.
For defects that overlap more than $10\%$ of the query tokens, the advantage narrows because the $25\%$ cap leaves part of the defect out.
In \Cref{fig:qual}, all three selectors spend most of their tokens away from the defect, but only \ours also keeps it.
Across all budgets and between fixed and adaptive ratios, our accuracy varies by less than half a point because most defect tokens are already kept at the smallest budget.
Which tokens are chosen therefore matters more than how many.

The defect tokens matter because the MLLM's answer depends on them, not on the rest (\Cref{tab:occlusion}).
Removing them from the full input lowers Avg by 13.96, whereas removing as many non-defect tokens changes it by only 0.09, and our selection exceeds the full input only with them.

\subsection{Ablation and Analysis}
\label{sec:exp-ablation}

\begin{table}[t]
  \centering
  \caption{Component ablation on MMAD with Qwen2.5-VL-7B.
  Prune: keep the query tokens least similar to the reference image ($1-R_t$).
  Mem.: rank them by discrepancy from the normal memory ($A_t$) instead.
  Sim.: rank them by the selection score $T_t$ of \Cref{eq:score}.
  Adapt.: adaptive retention.
  Ref.: reference pruning.
  Cue: spatial cue.
  Parentheses give the difference from the previous row.}
  \label{tab:components}
  \vspace{-6pt}
  \footnotesize
  \setlength{\tabcolsep}{3.2pt}
  \newcommand{\tabdelta}[1]{\,{\scriptsize(#1)}}
  \sbox0{%
  \begin{tabular}{@{}cccccc c c@{}}
    \toprule
    \multicolumn{6}{c}{\textbf{Component}} & \multirow{2}{*}[-1.2pt]{\shortstack{\textbf{Visual}\\\textbf{tokens}}} & \multirow{2}{*}[-1.2pt]{\textbf{Avg$\uparrow$}} \\
    \cmidrule(lr){1-6}
    \textbf{Prune} & \textbf{Mem.} & \textbf{Sim.} & \textbf{Adapt.} & \textbf{Ref.} & \textbf{Cue} & & \\
    \midrule
    \multicolumn{6}{c}{\textit{Full input (no pruning)}} & 100\% & 66.41\phantom{\tabdelta{+0.00}} \\
    \specialrule{\lightrulewidth}{1pt}{1pt}
    \checkmark &  &  &  &  &  & 56.5\% & 64.90\tabdelta{--1.51} \\
    \checkmark & \checkmark &  &  &  &  & 56.5\% & 66.88\tabdelta{+1.98} \\
    \checkmark & \checkmark & \checkmark &  &  &  & 56.5\% & 67.23\tabdelta{+0.35} \\
    \checkmark & \checkmark & \checkmark & \checkmark &  &  & 56.7\% & 67.28\tabdelta{+0.05} \\
    \checkmark & \checkmark & \checkmark & \checkmark & \checkmark &  & 13.4\% & 67.33\tabdelta{+0.05} \\
    \checkmark & \checkmark & \checkmark & \checkmark & \checkmark & \checkmark & 13.4\% & 68.93\tabdelta{+1.60} \\
    \bottomrule
  \end{tabular}}%
  \vspace{-2.5pt}%
  \ifdim\wd0>\columnwidth\resizebox{\columnwidth}{!}{\usebox0}\else\usebox0\fi
  \vspace{-6pt}
\end{table}

\begin{table}[t]
  \centering
  \caption{Adding reference images to the full input on MMAD with Qwen2.5-VL-7B.
  The full input receives the first $k$ (Refs) of MMAD's random normal reference images, and \ours also uses the offline normal memory and the spatial cue.}
  \label{tab:fewshot}
  \vspace{-6pt}
  \footnotesize
  \setlength{\tabcolsep}{3.5pt}
  \sbox0{%
  \begin{tabular}{@{}l r r c r r@{}}
    \toprule
    \textbf{Input} & \textbf{Refs} & \textbf{Visual tokens} & \textbf{Avg$\uparrow$} & \textbf{E2E (ms)$\downarrow$} & \textbf{FLOPs (T)$\downarrow$} \\
    \midrule
    Full input & 1 & 2,432  & 66.41 & 690   & 48.8  \\
    Full input & 2 & 3,647  & 65.72 & 1,002 & 73.2  \\
    Full input & 4 & 6,079  & 66.58 & 1,684 & 123.8 \\
    Full input & 8 & 10,942 & 65.98 & 3,061 & 232.4 \\
    \midrule
    \textbf{\ours}       & 1 & 327 & \textbf{68.93} & \textbf{422} & \textbf{23.3} \\
    \bottomrule
  \end{tabular}}%
  \ifdim\wd0>\columnwidth\resizebox{\columnwidth}{!}{\usebox0}\else\usebox0\fi
  \vspace{-6pt}
\end{table}

\begin{figure}[t]
  \centering
  \includegraphics[width=\columnwidth]{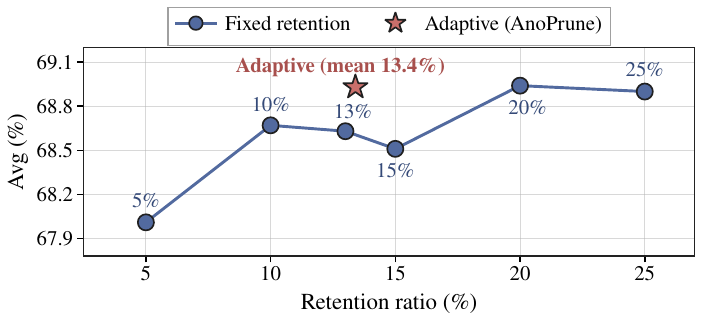}
  \caption{Fixed versus adaptive retention on MMAD with \mbox{Qwen2.5-VL-7B}.
  Each circle applies one retention ratio, the share of visual tokens kept, to every image.
  The star (\ours) sets the ratio of each image from the spatial coherence of its discrepancy map (\Cref{sec:method-retention}) and is plotted at the mean ratio, $13.4\%$.}
  \label{fig:adaptive}
  \vspace{-12pt}
\end{figure}

\noindent\textbf{Components.}
In \Cref{tab:components}, keeping the $13\%$ of query tokens least similar to the reference image (about the mean ratio of adaptive retention) falls below the full input, whereas ranking the same number of tokens by discrepancy from the normal memory exceeds it, so the value of the selection comes from the normal memory.
The similarity weight and adaptive retention raise Avg slightly, and reference pruning cuts the visual tokens from $56.7\%$ to $13.4\%$ without lowering Avg, so its role is to reduce cost.
The spatial cue finally raises Avg from 67.33 to 68.93, mainly through defect localization (61.26 to 70.75), which a fixed center cue raises only to 67.43 and a random cell lowers to 54.23.
When only the score of the complete method is changed, using the similarity $R_t$ alone (57.28) or the plain sum $A_t+R_t$ (65.98) falls below the full input, whereas other weightings of the discrepancy stay within 0.6 points of our method.

\noindent\textbf{Adaptive retention.}
\label{sec:exp-adaptive}
In \Cref{fig:adaptive}, adaptive retention keeps $13.4\%$ of the tokens on average and matches the accuracy of the $20\%$ and $25\%$ fixed ratios, which keep about 1.5 and 1.9 times as many tokens and therefore need a longer prefill.
It is only slightly above the fixed ratio with the same token count, so its value lies in reaching this point without choosing a ratio in advance.
The range \mbox{5--25\%} and the two anchors are set heuristically, and other choices mainly change the token count: they keep Avg between 68.66 and 69.26 while the mean retention moves from $9.2\%$ to $18.4\%$.
Larger defects also tend to receive larger budgets: coherence correlates with defect area (Spearman 0.53).

\noindent\textbf{Adding reference images.}
\label{sec:exp-fewshot}
Our method draws on many normal images, which raises the question whether the full input would gain as much from seeing more of them.
\Cref{tab:fewshot} gives the full input up to eight normal references: its end-to-end time grows almost linearly, to $4.4\times$ with eight, while Avg stays at the level of the single-reference input.
More references in the input do not reach \ours, which uses normal images only to select tokens.

\section{Conclusion}
\label{sec:conclusion}

We presented \ours, which answers industrial anomaly questions with a frozen MLLM by removing what is merely normal from its input.
Because the answer depends on the few tokens covering a defect, \ours keeps the query tokens that deviate most from a memory of normal features rather than those that stand out.
With Qwen2.5-VL-7B, it keeps $13.4\%$ of the visual tokens and runs $1.64\times$ faster, and it improves accuracy on four frozen MLLMs.
More broadly, our results suggest that normal images serve better as a standard for what to remove than as additional input.
This property suits industrial inspection, where normal images are easy to collect but defects are rare and diverse.
A new product needs only its normal images to build a memory, without retraining, defect samples, or a separate expert detector.
The shorter input also lowers the latency and compute of every query, so the same frozen MLLM can answer more inspection queries on the same hardware.

{
    \small
    \bibliographystyle{ieeenat_fullname}
    \bibliography{main}
}

\clearpage
\renewcommand{\thetable}{\Alph{table}}
\renewcommand{\thefigure}{\Alph{figure}}
\renewcommand{\thealgorithm}{\Alph{algorithm}}
\renewcommand{\theequation}{S\arabic{equation}}
\renewcommand{\theHtable}{supp.\Alph{table}}
\renewcommand{\theHfigure}{supp.\Alph{figure}}
\renewcommand{\theHequation}{supp.S\arabic{equation}}
\setcounter{table}{0}
\setcounter{figure}{0}
\setcounter{equation}{0}
\maketitlesupplementary

This supplementary material provides further details and results for the main paper.
The contents are organized as follows:
\begin{itemize}
  \item \textbf{Appendix~\ref{sec:supp-impl}}: Implementation details of our method, the compared methods, the datasets and metrics, and the cost measurement.
  \item \textbf{Appendix~\ref{sec:supp-results}}: Additional experimental results on five backbones with and without the spatial cue, free-form questions on VisA-D\&R, anomaly-map selectors, adding back unselected tokens, the normal memory, the selection score and hyperparameters, reference-token selectors, and the spatial cue.
  \item \textbf{Appendix~\ref{sec:supp-qual}}: Qualitative comparisons with generic token selectors on each dataset, examples of adaptive retention, and failure cases.
\end{itemize}

\appendix
\crefalias{section}{appendix}
\crefalias{subsection}{subappendix}
\section{Experimental Details}
\label{sec:supp-impl}

\subsection{Implementation Details}
\label{sec:supp-impl-method}

\noindent\textbf{Offline construction.}
\Cref{alg:offline} summarizes the offline steps, which run once per backbone and use only normal training images.
The features come from block $L/2$ of the $L$-block vision encoder, the 16th of 32 blocks for Qwen2.5-VL (7B and 3B) and the 12th of 24 blocks for InternVL3 (8B and 2B).
For each category $c$, the patch features $F_c$ of all normal training images $\mathcal{X}_c$ are normalized to unit length, and a greedy coreset~\cite{sener2018coreset,roth2022patchcore}, selected by furthest-point sampling under cosine distance, keeps $10\%$ of them as the normal memory.
The images in $\mathcal{X}_c$ are the normal images of the training split, without the validation images of MVTec LOCO.
The anchors $Q_{75}$ and $Q_{95}$ are percentiles of $E$ over 60 evenly spaced normal training images per category, pooled over all categories into the set $\mathcal{E}_{\mathrm{cal}}$, so that each backbone has a single pair of anchors.

\noindent\textbf{Online selection.}
\Cref{alg:online} summarizes the selection for one question with the symbols of Sec.~3 of the main paper.
It reuses the block-$L/2$ features that the encoder already computes for the MLLM, so it adds no encoder pass.
The similarity $s_i$ is the cosine similarity without clipping, so the weight $0.5+0.5R_t$ in Eq.~(2) of the main paper lies in $[0,1]$.
When the discrepancy map has zero variance, Moran's $I$ is undefined and we set $\mathcal{I}(a)=0$, which gives the smallest retention ratio.
The kept query tokens $\mathcal{S}_Q$ and reference tokens $\mathcal{S}_R$ keep their original position indices, which are the three-dimensional M-RoPE indices for Qwen2.5-VL.
The spatial cue names one of nine cells: top-left, top-center, top-right, center-left, center, center-right, bottom-left, bottom-center, and bottom-right.

For InternVL3, which splits an image into at most 12 local tiles of $448{\times}448$ pixels and adds a downscaled thumbnail of the whole image, the normal memory, $A_t$, and $R_t$ are computed on the local tiles and the thumbnail in the same way as on a single image.
$E$ is computed on the mosaic of local tiles without the thumbnail, so that the neighbors in Moran's $I$ are neighbors in the image.
The reference budget $K_R$ is divided between the local tiles and the thumbnail in proportion to their token counts, by the largest-remainder method, and the grid is applied to each part.

\noindent\textbf{Computation and environment.}
Features are compared by cosine similarity in half precision.
The coreset computes its distances on a 128-dimensional Gaussian random projection to reduce their cost, while the stored and compared features keep their full dimension.
The token budgets of Eq.~(6) of the main paper round half to even.
The MLLMs run in bfloat16 with FlashAttention-2.
Qwen2.5-VL receives each image at a resolution of 64 to 1,280 visual tokens, each covering $28{\times}28$ pixels.
All experiments run on NVIDIA RTX A6000 GPUs (48\,GB) with Python~3.11.5, PyTorch~2.5.1 with CUDA~12.1, Transformers~5.14.0, and FlashAttention~2.8.3.

\subsection{Compared Methods}
\label{sec:supp-impl-compared}

\noindent\textbf{Evidence-augmented systems.}
Table~1 of the main paper compares our method with two evidence-augmented systems, MMAD PatchCore-BBox~\cite{jiang2025mmad} and EAGLE~\cite{peng2026eagle}, which keep the MLLM frozen and add the output of an anomaly expert to its input.
Both run with Qwen2.5-VL-7B and use a PatchCore~\cite{roth2022patchcore} expert with WideResNet-50 features, a $10\%$ coreset, and $5$ nearest neighbors, built from all normal training images of each category, the same images our normal memory uses.
MMAD PatchCore-BBox turns the expert's anomaly map into at most two bounding boxes with MMAD's post-processing and always appends the image with the boxes and MMAD's sentence describing them.
MMAD's code builds the expert from the single reference image, so in this comparison the expert of MMAD PatchCore-BBox sees more normal data than in its original setting.
EAGLE adds a textual prior with its expert's prediction, appends a bounding-box image only when the expert flags an anomaly, and sharpens attention inside the language model.
We run its official implementation and settings.

\begin{algorithm}[t]
  \caption{Offline construction for one backbone.}
  \label{alg:offline}
  \small
  \begin{algorithmic}[1]
    \Require normal training images $\mathcal{X}_c$ of every category $c$, frozen vision encoder
    \Ensure normal memories $\mathcal{M}_c$, anchors $Q_{75}$ and $Q_{95}$
    \State $\mathcal{E}_{\mathrm{cal}} \gets \emptyset$
    \For{each category $c$}
      \State $F_c \gets$ unit-length block-$L/2$ features of all patches of $\mathcal{X}_c$
      \State $\mathcal{M}_c \gets$ greedy coreset of $10\%$ of $F_c$
      \For{each of 60 evenly spaced images in $\mathcal{X}_c$}
        \State $a=\{a_i\} \gets$ Eq.~(1) of the main paper, ignoring memory entries with cosine similarity above $0.9995$
        \State $\mathcal{E}_{\mathrm{cal}} \gets \mathcal{E}_{\mathrm{cal}} \cup \{\operatorname{clip}(\mathcal{I}(a),0,1)\}$
      \EndFor
    \EndFor
    \State $Q_{75}, Q_{95} \gets$ 75th and 95th percentiles of $\mathcal{E}_{\mathrm{cal}}$
  \end{algorithmic}
\end{algorithm}

\begin{algorithm}[t]
  \caption{Online selection for one question.}
  \label{alg:online}
  \small
  \begin{algorithmic}[1]
    \Require query image $I_Q$, reference image $I_R$, question, $\mathcal{M}_c$, $Q_{75}$, $Q_{95}$
    \Ensure answer of the frozen MLLM
    \State encode $I_Q$ and $I_R$ once and take the block-$L/2$ features $q_i$ and $f_j$
    \State $a_i \gets 1-\max_{m\in\mathcal{M}_c}\cos(q_i,m)$ and $s_i \gets \max_j \cos(q_i,f_j)$
    \State $A_t \gets \max_{i\in\mathcal{P}(t)} a_i$, $R_t \gets \max_{i\in\mathcal{P}(t)} s_i$, and $T_t \gets A_t(0.5+0.5R_t)$
    \State $E \gets \operatorname{clip}(\mathcal{I}(a),0,1)$, $K_Q \gets \operatorname{round}(\rho(E)N_Q)$, and $K_R \gets \operatorname{round}(\rho(E)N_R)$
    \State $\mathcal{S}_Q \gets \operatorname{TopK}(T_t, K_Q)$ and $\mathcal{S}_R \gets$ the $K_R$ reference tokens on the uniform grid
    \State cell $\gets$ the $3{\times}3$ cell that contains most of the $5\%$ query tokens with the highest $A_t$
    \State give the MLLM the tokens in $\mathcal{S}_Q$ and $\mathcal{S}_R$ at their original positions, the cue sentence for the cell, and the question
  \end{algorithmic}
\end{algorithm}

\noindent\textbf{Token selectors.}
Table~3 of the main paper compares selection criteria at the same budget, not the speedups of the original methods.
Every selector therefore keeps as many query tokens per image as our method, uses our uniform reference pruning, receives no spatial cue, and passes its tokens to a single prefill.
\begin{itemize}
  \item \textbf{Simple.} Random keeps random tokens and is averaged over five seeds, Uniform grid keeps the tokens on our uniform grid, and Token norm keeps the tokens with the largest $L_2$ norm of the visual embedding at the language-model input.
  \item \textbf{Attention.} FastV~\cite{chen2024fastv} ranks visual tokens by the attention they receive from the last token in an early layer of the language model, and the selected tokens are given to a new prefill instead of being removed inside the layers. VisionZip~\cite{yang2025visionzip} ranks tokens by the attention they receive in the last full-attention block of the vision encoder, averaged over all tokens because the encoder of Qwen2.5-VL has no class token. We keep only its dominant tokens, because its contextual tokens merge several tokens that position-based recall cannot measure, and adding them changes Avg only from 60.84 to 60.95 at the budget of our method.
  \item \textbf{Text-aware.} SparseVLM~\cite{zhang2025sparsevlm} ranks visual tokens in the same layer as FastV by the mean attention from the text tokens whose attention to visual tokens is at least the average. Its progressive pruning and token recycling are not used.
  \item \textbf{Diversity.} DivPrune~\cite{alvar2025divprune} keeps a diverse subset by greedy $k$-center selection under cosine distance on the visual embeddings at the language-model input.
  \item \textbf{Sensitivity.} ZOO-Prune~\cite{kim2026zooprune} estimates the sensitivity of each token by zeroth-order differences at the projection layer, with $m=64$ random directions and step $h=0.01$ as in its paper, and selects tokens greedily by sensitivity weighted by diversity.
  \item \textbf{Anomaly-aware.} We take only the selection modules of two video anomaly MLLMs, without their training. LAVIDA~\cite{lavida2026} works on the query image alone. It keeps the tokens of highest local density among the visual embeddings, measured with $k=8$ nearest neighbors, which the paper does not specify, and merges the other tokens into them by reverse attention, which we keep because it changes neither the number nor the positions of the kept tokens. \Cref{sec:supp-mapsel} explains why it falls below Random. SETS of VA-GPT~\cite{vagpt2025} keeps the positions whose features differ most, in $L_1$ distance, from the same positions of the normal reference image, which takes the place of the previous frame. SETS (DINOv2) computes it on DINOv2~\cite{oquab2024dinov2} features, with the image resized so that the patch grid of DINOv2 matches the token grid, and SETS (VLM) on the visual embeddings of the MLLM.
\end{itemize}

\subsection{Datasets and Metrics}
\label{sec:supp-impl-data}

\noindent\textbf{Benchmark.}
MMAD~\cite{jiang2025mmad} evaluates MLLMs on industrial anomaly detection with multiple-choice questions.
It is built from four public anomaly detection datasets, MVTec AD, MVTec LOCO, VisA, and GoodsAD, and poses 39,672 questions on 8,366 images of their 38 product categories in seven tasks.
We use its five defect-centered tasks: anomaly discrimination and defect classification, localization, description, and analysis.
Following MoXpert~\cite{chen2026moxpert}, we leave out its object classification and object analysis tasks, which test general object understanding rather than anomaly understanding.
\Cref{tab:supp-counts} counts the questions of the five tasks on each source dataset, 27,355 questions on 8,326 images.
The other 40 images of MMAD are normal GoodsAD images with only object questions, so the image counts match those reported by MMAD except for GoodsAD.
The four source datasets are summarized below with the statistics reported in their papers.
\begin{itemize}
  \item \textbf{MVTec AD}~\cite{bergmann2019mvtec} contains 5,354 high-resolution images of 15 categories, 5 textures and 10 objects. Its 3,629 training and validation images are defect-free, and its 1,725 test images contain both normal and anomalous images.
  \item \textbf{MVTec LOCO}~\cite{bergmann2022loco} contains 5 object categories with both structural and logical anomalies. It has 1,772 training, 304 validation, and 1,568 test images, and the test images comprise 575 normal images, 432 with structural anomalies, and 561 with logical anomalies.
  \item \textbf{VisA}~\cite{zou2022visa} contains 10,821 high-resolution images, 9,621 normal and 1,200 anomalous, of 12 objects in 3 domains, including objects with complex structures and images with multiple instances.
  \item \textbf{GoodsAD}~\cite{goodsad2024} contains 6,124 images of 6 categories of supermarket goods, 4,464 normal and 1,660 anomalous, at a resolution of $3000{\times}3000$.
\end{itemize}

\begin{table}[t]
  \centering
  \caption{Evaluated MMAD questions per source dataset and task. The counts come from MMAD's released annotation file. Images counts the images with at least one of these questions. An image has at most one discrimination question, and 29 images have none. Columns follow Table~1 of the main paper.}
  \label{tab:supp-counts}
  \footnotesize
  \setlength{\tabcolsep}{2.5pt}
  \begin{tabular}{l r r r r r r r}
    \toprule
    \textbf{Dataset} & \textbf{Images} & \textbf{Disc.} & \textbf{Cls.} & \textbf{Loc.} & \textbf{Desc.} & \textbf{Ana.} & \textbf{Total} \\
    \midrule
    MVTec AD   & 1,691 & 1,691 & 1,205 & 1,193 & 1,213 & 1,205 & 6,507 \\
    MVTec LOCO & 1,566 & 1,565 &   982 &   982 &   974 &   954 & 5,457 \\
    VisA       & 2,141 & 2,141 & 1,190 & 1,197 & 1,190 & 1,163 & 6,881 \\
    GoodsAD    & 2,928 & 2,900 & 1,311 & 1,506 & 1,333 & 1,460 & 8,510 \\
    \midrule
    Total      & 8,326 & 8,297 & 4,688 & 4,878 & 4,710 & 4,782 & 27,355 \\
    \bottomrule
  \end{tabular}
\end{table}

\noindent\textbf{Input prompt.}
We use the prompt of MMAD's evaluation code, which gives an instruction, the reference image, the query image, and the question in this order.
The reference image is the first of the random templates that MMAD lists for each query image, and the inputs with $k$ references in Table~6 of the main paper use the first $k$ of them.
MMAD also releases domain knowledge, a text for each category that experts wrote with the help of language models to describe its normal appearance and its defect types.
In the setting with domain knowledge (Table~1 of the main paper), the text for the category of the query image is inserted before the reference image as in MMAD's code.
Our pruning removes only visual tokens and leaves this text unchanged.
The spatial cue sentence of Sec.~3.4 of the main paper, about 16 tokens, follows the query image.
All compared inputs use this prompt, and the evidence-augmented systems add their evidence around the query image (\Cref{sec:supp-impl-compared}).

\noindent\textbf{Scoring.}
Each question is asked in a separate prompt, and the MLLM generates its answer greedily.
Following MMAD's evaluation code, the prediction is the last option letter that MMAD's regular expression finds in the output, and the output is matched to the option texts when no letter is found.
Each task is scored separately on each source dataset, with anomaly discrimination as the mean of the accuracies on normal and anomalous images, and the four datasets are averaged with equal weight.
Avg is the mean of the five tasks.

\noindent\textbf{Evidence metrics.}
The evidence metrics use the ground-truth defect masks released with each source dataset.
We resize each mask by nearest-neighbor sampling to $4{\times}4$ points per query token and call a query token defective if any of its points lies on the mask.
For an anomalous image with at least one defective token, let $\mathcal{G}$ be the set of defective query tokens and $\mathcal{S}_Q$ the set of kept query tokens.
Then
\begin{equation}
  \mathrm{Recall}=\frac{|\mathcal{S}_Q\cap\mathcal{G}|}{|\mathcal{G}|}, \qquad \mathrm{Area}=\frac{|\mathcal{G}|}{N_Q},
\end{equation}
and a complete miss is the case $\mathcal{S}_Q\cap\mathcal{G}=\emptyset$.
Recall is averaged over images, and the complete-miss rate is the share of images with a complete miss.
Tiny defects are those with an area of at most $1\%$.

\subsection{Online Cost}
\label{sec:supp-impl-cost}

\begin{table*}[t]
  \centering
  \newcommand{\tabdelta}[1]{\,{\scriptsize(#1)}}
  \newcommand{\nocue}{\textbf{\ours} w/o spatial cue}
  \caption{Accuracy (\%) and efficiency with five frozen backbones on MMAD. The full-input and our rows of the first four backbones repeat Table~2 of the main paper, and the rows without the spatial cue keep the same tokens as our method. Only the normal memory and the two anchors are rebuilt for each backbone, and parentheses give the difference from the full input of the same backbone. Speedup is the E2E time of that full input divided by that of the row.}
  \label{tab:supp-backbone}
  \footnotesize
  \setlength{\tabcolsep}{1.6pt}
  \sbox0{%
  \begin{tabular}{@{}l l r c c c c c c r r r r@{}}
    \toprule
    \multirow{2}{*}[-1.6pt]{\textbf{Backbone}} & \multirow{2}{*}[-1.6pt]{\textbf{Input}} & \multirow{2}{*}[-2.2pt]{\shortstack[r]{\textbf{Visual}\\[1pt]\textbf{tokens}}} & \multirow{2}{*}[-1.6pt]{\textbf{Disc.$\uparrow$}} & \multirow{2}{*}[-1.6pt]{\textbf{Cls.$\uparrow$}} & \multirow{2}{*}[-1.6pt]{\textbf{Loc.$\uparrow$}} & \multirow{2}{*}[-1.6pt]{\textbf{Desc.$\uparrow$}} & \multirow{2}{*}[-1.6pt]{\textbf{Ana.$\uparrow$}} & \multirow{2}{*}[-1.6pt]{\textbf{Avg$\uparrow$}} & \multicolumn{2}{c}{\textbf{Latency (ms)}} & \multirow{2}{*}[-1.6pt]{\textbf{Speedup$\uparrow$}} & \multirow{2}{*}[-2.2pt]{\shortstack[r]{\textbf{FLOPs}\\[1pt]\textbf{(T)$\downarrow$}}} \\[-1.5pt]
    \cmidrule[0.2pt](lr){10-11}
    & & & & & & & & & \textbf{Prefill$\downarrow$} & \textbf{E2E$\downarrow$} & & \\
    \midrule
    \multirow{3}{*}{Qwen2.5-VL-7B}
      & Full input & 2,432 & 71.41 & 56.51 & 61.31 & 64.45 & 78.40 & 66.41 & 404 & 690 & 1.00$\times$ & 48.8 \\
      & \nocue     & 327   & 72.97\tabdelta{+1.56} & 56.42\tabdelta{$-$0.09} & 61.26\tabdelta{$-$0.05} & 65.56\tabdelta{+1.11} & 80.44\tabdelta{+2.04} & 67.33\tabdelta{+0.92} & 89 & 422 & 1.64$\times$ & 23.1 \\
      & \textbf{\ours} & 327 & 72.47\tabdelta{+1.06} & 55.55\tabdelta{$-$0.96} & 70.75\tabdelta{+9.44} & 65.82\tabdelta{+1.37} & 80.07\tabdelta{+1.67} & 68.93\tabdelta{+2.52} & 90 & 422 & 1.64$\times$ & 23.3 \\
    \midrule
    \multirow{3}{*}{Qwen2.5-VL-3B}
      & Full input & 2,432 & 62.61 & 47.52 & 54.01 & 67.06 & 80.71 & 62.38 & 199 & 526 & 1.00$\times$ & 29.0 \\
      & \nocue     & 334   & 61.64\tabdelta{$-$0.97} & 48.62\tabdelta{+1.10} & 53.48\tabdelta{$-$0.53} & 68.48\tabdelta{+1.42} & 82.38\tabdelta{+1.67} & 62.92\tabdelta{+0.54} & 46 & 420 & 1.25$\times$ & 19.8 \\
      & \textbf{\ours} & 334 & 61.98\tabdelta{$-$0.63} & 48.32\tabdelta{+0.80} & 63.12\tabdelta{+9.11} & 68.91\tabdelta{+1.85} & 82.31\tabdelta{+1.60} & 64.93\tabdelta{+2.55} & 46 & 421 & 1.25$\times$ & 19.9 \\
    \midrule
    \multirow{3}{*}{InternVL3-8B}
      & Full input & 4,843 & 65.22 & 54.76 & 53.98 & 68.72 & 80.90 & 64.72 & 832 & 1,036 & 1.00$\times$ & 88.8 \\
      & \nocue     & 781   & 67.49\tabdelta{+2.27} & 56.12\tabdelta{+1.36} & 50.60\tabdelta{$-$3.38} & 69.71\tabdelta{+0.99} & 80.88\tabdelta{$-$0.02} & 64.96\tabdelta{+0.24} & 160 & 470 & 2.20$\times$ & 35.7 \\
      & \textbf{\ours} & 781 & 66.70\tabdelta{+1.48} & 55.59\tabdelta{+0.83} & 62.61\tabdelta{+8.63} & 69.34\tabdelta{+0.62} & 81.35\tabdelta{+0.45} & 67.12\tabdelta{+2.40} & 160 & 470 & 2.20$\times$ & 35.9 \\
    \midrule
    \multirow{3}{*}{InternVL3-2B}
      & Full input & 4,843 & 57.21 & 40.36 & 46.75 & 62.32 & 76.30 & 56.59 & 203 & 402 & 1.00$\times$ & 30.7 \\
      & \nocue     & 769   & 59.52\tabdelta{+2.31} & 43.29\tabdelta{+2.93} & 45.62\tabdelta{$-$1.13} & 62.51\tabdelta{+0.19} & 78.51\tabdelta{+2.21} & 57.89\tabdelta{+1.30} & 52 & 323 & 1.24$\times$ & 22.9 \\
      & \textbf{\ours} & 769 & 61.90\tabdelta{+4.69} & 43.18\tabdelta{+2.82} & 59.50\tabdelta{+12.75} & 63.10\tabdelta{+0.78} & 79.32\tabdelta{+3.02} & 61.40\tabdelta{+4.81} & 52 & 325 & 1.24$\times$ & 22.9 \\
    \midrule
    \multirow{3}{*}{LLaVA-NeXT-7B}
      & Full input & 5,140 & 52.04 & 39.32 & 42.01 & 53.19 & 71.32 & 51.58 & 928 & 1,049 & 1.00$\times$ & 93.8 \\
      & \nocue     & 699   & 53.54\tabdelta{+1.50} & 39.92\tabdelta{+0.60} & 45.28\tabdelta{+3.27} & 57.66\tabdelta{+4.47} & 69.07\tabdelta{$-$2.25} & 53.10\tabdelta{+1.52} & 146 & 353 & 2.97$\times$ & 16.6 \\
      & \textbf{\ours} & 699 & 53.72\tabdelta{+1.68} & 39.40\tabdelta{+0.08} & 63.36\tabdelta{+21.35} & 56.95\tabdelta{+3.76} & 69.79\tabdelta{$-$1.53} & 56.64\tabdelta{+5.06} & 148 & 354 & 2.96$\times$ & 16.8 \\
    \bottomrule
  \end{tabular}}%
  \ifdim\wd0>\textwidth\resizebox{\textwidth}{!}{\usebox0}\else\usebox0\fi
\end{table*}

\noindent\textbf{Latency.}
Latency is measured on 200 test images, 50 from each source dataset at even intervals, with the first question of each image, one question at a time on one RTX A6000 GPU.
E2E time covers the stages listed in Sec.~4.1 of the main paper, and Prefill is its language-model prefill stage.
Each stage is timed with CUDA events after 30 warm-up runs and repeated 10 to 20 times, and the median of the repetitions gives its time for each image.
We report the median over the 200 images, and a condition that appears in several tables is reported with the same measurement.
The E2E time of MMAD PatchCore-BBox includes its bounding-box post-processing, which runs on the CPU.

\noindent\textbf{FLOPs and visual tokens.}
FLOPs count one forward pass for each image, including the vision encoder, any expert, our evidence computation, and the language-model prefill.
Dense operations are counted with the FLOP counter of PyTorch, and attention in the vision encoder and the language model is added analytically or counted under eager attention, with only the causal half in the language model, so the count does not depend on the attention implementation.
The language-model head is counted only at the last position, which gives the answer logits.
CPU post-processing is not counted.
We report the median over the same 200 images.
Visual tokens is the mean number of visual tokens given to the language model for each image, over all evaluated images, including the tokens of added evidence images.
Building the normal memories and calibrating the anchors are offline steps and are not included in the online cost. The cost of building the memories is given in \Cref{sec:supp-memory}.

\section{Additional Experimental Results}
\label{sec:supp-results}

\subsection{Generalization Across Backbones}
\label{sec:supp-backbone}

\Cref{tab:supp-backbone} extends Table~2 of the main paper with LLaVA-NeXT-7B~\cite{liu2024llavanext} and with our selection without the spatial cue on every backbone.
LLaVA-NeXT-7B connects a frozen CLIP encoder to Mistral-7B and splits each image into tiles, which we handle as for InternVL3, and the method is applied unchanged, rebuilding only the normal memory and the two anchors.
Its Avg improves from 51.58 to 56.64 with fewer visual tokens and FLOPs and a $2.96\times$ speedup.
Without the spatial cue, our selection alone raises Avg on all five backbones, by 0.24 to 1.52 points, and the cue adds most of the gain on defect localization, as for Qwen2.5-VL-7B in Table~1 of the main paper.

\subsection{Free-Form Questions}
\label{sec:supp-freeform}

\begin{table*}[t]
  \centering
  \caption{Comparison of token selectors at the same budget on VisA-D\&R~\cite{xu2025anomalyov} with Qwen2.5-VL-7B, using its official prompt with the query image alone and without the spatial cue. Every selector keeps as many query tokens per image as our method, and categories follow Table~3 of the main paper. Anomaly detection gives the class-mean scores (\%) of the official script, and reasoning scores the first turn (low-level) and the later turns (complex), with the LLM-Score from Qwen3-32B~\cite{yang2025qwen3} in place of GPT-4.}
  \label{tab:supp-visadr}
  \footnotesize
  \setlength{\tabcolsep}{3.5pt}
  \sbox0{%
  \begin{tabular}{@{}l l r c c c c c c c c c@{}}
    \toprule
    \multirow{2}{*}[-1.6pt]{\textbf{Category}} & \multirow{2}{*}[-1.6pt]{\textbf{Selector}} & \multirow{2}{*}[-2.2pt]{\shortstack[r]{\textbf{Visual}\\[1pt]\textbf{tokens}}} & \multicolumn{4}{c}{\textbf{Anomaly Detection}} & \multicolumn{3}{c}{\textbf{Low-level Reasoning}} & \multicolumn{2}{c}{\textbf{Complex Reasoning}} \\[-1.5pt]
    \cmidrule[0.2pt](lr){4-7} \cmidrule[0.2pt](lr){8-10} \cmidrule[0.2pt](lr){11-12}
    & & & \textbf{Accuracy} & \textbf{Precision} & \textbf{Recall} & \textbf{F1-score} & \textbf{ROUGE-L} & \textbf{SBERT} & \textbf{LLM-Score} & \textbf{SBERT} & \textbf{LLM-Score} \\
    \midrule
    No pruning       & Full input     & 1,246 & 61.42 & \textbf{94.34} & 38.10 & 46.67 & 0.138 & 0.491 & 1.28 & 0.583 & 5.10 \\
    \midrule
    Simple           & Random & 89    & 50.07 & 81.67 & 15.50 & 23.67 & 0.133 & 0.479 & 0.69 & 0.576 & 4.62 \\
                     & Uniform grid   & 89    & 50.66 & 84.01 & 15.60 & 23.59 & 0.132 & 0.477 & 0.60 & 0.575 & 4.53 \\
                     & Token norm     & 89    & 56.91 & 75.18 & 25.50 & 35.92 & 0.139 & 0.487 & 0.83 & 0.582 & 4.82 \\
    \midrule
    Attention        & FastV~\cite{chen2024fastv}         & 89 & 53.36 & 79.84 & 17.60 & 25.71 & 0.137 & 0.486 & 0.80 & 0.573 & 4.48 \\
                     & VisionZip~\cite{yang2025visionzip} & 89 & 59.05 & 93.25 & 32.70 & 41.19 & \textbf{0.145} & \textbf{0.497} & 1.33 & 0.578 & 4.81 \\
    Text-aware       & SparseVLM~\cite{zhang2025sparsevlm} & 89 & 55.39 & 78.00 & 20.90 & 29.24 & 0.139 & 0.493 & 0.92 & 0.577 & 4.62 \\
    Diversity        & DivPrune~\cite{alvar2025divprune}   & 89 & 57.84 & 77.60 & 33.50 & 42.38 & 0.136 & 0.482 & 1.06 & 0.582 & 5.07 \\
    Sensitivity      & ZOO-Prune~\cite{kim2026zooprune}    & 89 & 58.15 & 89.23 & 30.40 & 41.07 & 0.135 & 0.480 & 1.08 & 0.586 & 5.10 \\
    \midrule
    Anomaly-aware    & LAVIDA~\cite{lavida2026}            & 89 & 45.22 & 60.00 & 4.90 & 8.54 & 0.131 & 0.464 & 0.23 & 0.564 & 4.24 \\
    \midrule
    Normality-guided & \textbf{\ours} & 89    & \textbf{69.49} & 91.42 & \textbf{51.00} & \textbf{61.39} & 0.139 & 0.486 & \textbf{1.69} & \textbf{0.587} & \textbf{5.35} \\
    \bottomrule
  \end{tabular}}%
  \ifdim\wd0>\textwidth\resizebox{\textwidth}{!}{\usebox0}\else\usebox0\fi
\end{table*}

To test our token selection beyond multiple-choice questions, we evaluate it on VisA-D\&R~\cite{xu2025anomalyov}, which asks a free-form yes/no question on VisA images and, on its anomalous images, multi-turn questions that ask for a description of the defect and for its cause, effect, and prevention.
We use its official prompt and scoring with the query image alone, while our method builds its normal memory from the normal training images of VisA, none of which appears among the VisA-D\&R images, as verified by file content.
Detection is scored by the class-mean accuracy, precision, recall, and F1-score (\%) of the official script, and reasoning by ROUGE-L, SBERT similarity, and a 0 to 10 LLM-Score for the first turn (low-level) and by SBERT and LLM-Score for the later turns (complex), with Qwen3-32B~\cite{yang2025qwen3} in place of GPT-4 as the judge.
Without a reference image, our method keeps the query tokens with the highest discrepancy $A_t$ at the adaptive retention and adds no spatial cue.
\Cref{tab:supp-visadr} shows that our selection raises detection accuracy from 61.42 to 69.49 and the LLM-Score of both reasoning levels.
We compare it with the selectors of Table~3 of the main paper except SETS, which needs a reference image.
At the same budget, no other selector, including Random averaged over three seeds, reaches the detection accuracy of the full input or our LLM-Score.

\subsection{Anomaly-Map Selectors}
\label{sec:supp-mapsel}

\begin{table*}[t]
  \centering
  \caption{Anomaly-map selection on MMAD with Qwen2.5-VL-7B. The PatchCore selector ranks the query tokens by a PatchCore anomaly map instead of our discrepancy. Both selectors keep the same number of tokens per image and use no spatial cue. The full-input row and our row repeat Table~1 of the main paper, and the columns follow it. The E2E time of the PatchCore selector includes our discrepancy computation, which sets its number of tokens.}
  \label{tab:supp-mapsel}
  \footnotesize
  \setlength{\tabcolsep}{4pt}
  \begin{tabular}{@{}l r c c c c c c r r r@{}}
    \toprule
    \multirow{2}{*}[-1.6pt]{\textbf{Method}} & \multirow{2}{*}[-2.2pt]{\shortstack[r]{\textbf{Visual}\\[1pt]\textbf{tokens}}} & \multirow{2}{*}[-1.6pt]{\textbf{Disc.$\uparrow$}} & \multirow{2}{*}[-1.6pt]{\textbf{Cls.$\uparrow$}} & \multirow{2}{*}[-1.6pt]{\textbf{Loc.$\uparrow$}} & \multirow{2}{*}[-1.6pt]{\textbf{Desc.$\uparrow$}} & \multirow{2}{*}[-1.6pt]{\textbf{Ana.$\uparrow$}} & \multirow{2}{*}[-1.6pt]{\textbf{Avg$\uparrow$}} & \multicolumn{2}{c}{\textbf{Latency (ms)}} & \multirow{2}{*}[-1.6pt]{\textbf{FLOPs (T)$\downarrow$}} \\
    \cmidrule[0.2pt](lr){9-10}
    & & & & & & & & \textbf{Prefill$\downarrow$} & \textbf{E2E$\downarrow$} & \\
    \midrule
    Full input                    & 2,432 & 71.41 & 56.51 & \textbf{61.31} & 64.45 & 78.40 & 66.41 & 404 & 690 & 48.8 \\
    PatchCore map selector        & 327   & 71.81 & \textbf{57.17} & 61.13 & \textbf{66.02} & 80.24 & 67.27 & \textbf{89} & 467 & 23.4 \\
    \textbf{\ours}                      & 327   & \textbf{72.97} & 56.42 & 61.26 & 65.56 & \textbf{80.44} & \textbf{67.33} & \textbf{89} & \textbf{422} & \textbf{23.1} \\
    \bottomrule
  \end{tabular}
\end{table*}

The PatchCore map selector is a variant of our method in which the anomaly map of the PatchCore expert in \Cref{sec:supp-impl-compared} replaces our discrepancy for ranking the query tokens.
The expert is built from the same normal training images as our memory, and its map is computed on the uncropped image so that it covers every query token.
It keeps as many query tokens per image as our method, set by our adaptive retention, and uses the same uniform reference pruning, and neither selector receives the spatial cue.
\Cref{tab:supp-mapsel} shows that the two selectors are comparable in accuracy (67.27 and 67.33) and both exceed the full input.
Both stay far above the generic and adapted selectors of Table~3 of the main paper, which reach at most 62.99 at the same budget, because both rank tokens by their deviation from normal data.
LAVIDA (adapted) even falls below Random in Table~3 of the main paper (54.06 against 59.01) because its rule keeps the highest-density tokens, which are mostly repeated background, while defect tokens are rare and have low density.
At the same budget, keeping the lowest-density tokens instead raises Avg to 62.14, above Random, and removing merging lowers it to 51.42, so the cause is the rule rather than the merging.

Because this number of tokens comes from our discrepancy map, the online cost of the PatchCore selector includes our discrepancy computation as well as its own map.
With the same tokens, the prefill is the same, and the end-to-end difference lies in preprocessing: the PatchCore selector spends about 41~ms on its map in addition to the 33~ms of our discrepancy computation.
Our method reaches comparable accuracy with the features that the MLLM's encoder already produces, without a separate detector backbone.

\subsection{Adding Back Unselected Tokens}
\label{sec:supp-addback}

Table~4 of the main paper shows that the answer depends on the few defect tokens, and we test the converse, whether the tokens that our method drops are merely redundant or actually harmful.
We add back unselected query tokens at random to the selection of our method, by $10\%$, $25\%$, and $50\%$ of the query tokens of each image, and keep the reference pruning and the spatial cue unchanged.
Since our selection keeps most defect tokens (Table~3 of the main paper), the added tokens are mostly normal, although some defect tokens can remain among them.
\Cref{tab:supp-addback} shows that Avg falls as more tokens are added, from 68.93 to 68.61, 68.37, and 67.90.

What lowers Avg is which tokens are added, not how many.
With a similar number of tokens, keeping the top $25\%$ of tokens by our score, the $25\%$ fixed ratio of Figure~6 of the main paper, keeps Avg at 68.90, whereas adding unselected tokens at random to our selection lowers it to 68.61.
Pruning therefore helps not only by keeping the defect tokens but also by removing the unselected tokens, which would otherwise lower the accuracy.

\begin{table}[t]
  \centering
  \caption{Adding back unselected tokens on MMAD with Qwen2.5-VL-7B. Unselected query tokens are added at random to the selection of our method, in percent of the query tokens of each image. The reference pruning and the spatial cue are unchanged. Columns follow Table~1 of the main paper. The gray row marks the setting of our method.}
  \label{tab:supp-addback}
  \footnotesize
  \setlength{\tabcolsep}{3pt}
  \begin{tabular}{l c c c c c c}
    \toprule
    \textbf{Added tokens (\%)} & \textbf{Disc.$\uparrow$} & \textbf{Cls.$\uparrow$} & \textbf{Loc.$\uparrow$} & \textbf{Desc.$\uparrow$} & \textbf{Ana.$\uparrow$} & \textbf{Avg$\uparrow$} \\
    \midrule
    \rowcolor{ourrow} 0 & 72.47 & \textbf{55.55} & \textbf{70.75} & \textbf{65.82} & \textbf{80.07} & \textbf{68.93} \\
    10          & \textbf{72.53} & 55.06 & 70.20 & 65.69 & 79.56 & 68.61 \\
    25          & 72.46 & 55.19 & 70.01 & 64.95 & 79.22 & 68.37 \\
    50          & 71.80 & 54.65 & 70.10 & 64.22 & 78.71 & 67.90 \\
    \bottomrule
  \end{tabular}
\end{table}

\subsection{Normal Memory}
\label{sec:supp-memory}

\begin{figure}[t]
  \centering
  \includegraphics[width=\columnwidth]{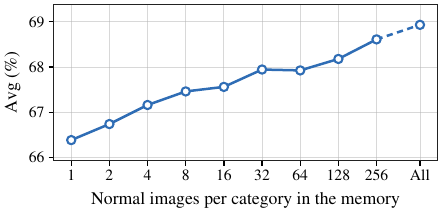}
  \caption{Effect of normal memory size. Avg of our method on MMAD with Qwen2.5-VL-7B when the normal memory is built from $N$ normal images per category. All uses all normal training images of each category.}
  \label{fig:supp-memory}
\end{figure}

\noindent\textbf{Memory size.}
We build the memory from the first $N$ normal training images of each category, with the same $10\%$ coreset.
The anchors and all other settings are unchanged.
A category with fewer than $N$ normal training images uses all of them.
As \Cref{fig:supp-memory} shows, Avg rises overall as $N$ grows, from 66.38 with one image per category to 68.61 with 256 images and 68.93 with all normal training images.
A larger memory covers more of the normal variation, as motivated in Sec.~3.2 of the main paper, so normal patches find close matches and the discrepancy stands out on the defects.
Even with a single normal image per category, our method matches the accuracy of the full input (66.38 against 66.41) while pruning most of the visual tokens, and eight images already exceed it (67.46), which makes it practical for new products with few normal images.

\noindent\textbf{Build cost.}
For Qwen2.5-VL-7B, building the memories of all 38 categories takes 0.86 GPU-hours for feature extraction and 4.05 GPU-hours for the greedy coreset on RTX A6000 GPUs.
This cost is paid once offline.
The memory of a category takes 75~MB to 1.3~GB in half precision, with a median of 465~MB, depending on its number of training images, and each question uses only its category's memory.

\noindent\textbf{Encoder block.}
To test the block at half the encoder depth, we build the memory and calibrate the anchors from blocks 8, 16, and 32 of the 32-block vision encoder, the last being the encoder output.
Since the retention ratio of Eq.~(5) of the main paper depends on how coherent the discrepancy map of each block is, every block keeps a fixed $13.4\%$ of the visual tokens, the mean ratio of our method, so that the blocks differ only in which tokens they select.
Block 16 therefore scores 68.60 rather than the 68.93 of our method with adaptive retention.
\Cref{tab:supp-depth} shows that block 16 outperforms both block 8 and the encoder output on every task.
The drop at the encoder output is consistent with the motivation of Sec.~3.2 of the main paper that the encoder output responds to semantic concepts rather than to local structure.

\begin{table}[t]
  \centering
  \caption{Encoder block of the normal memory on MMAD with Qwen2.5-VL-7B. The normal memory and the anchors come from three blocks of the 32-block vision encoder, and block 32 is the encoder output. Every row keeps $13.4\%$ of the visual tokens. Columns follow Table~1 of the main paper. The gray row marks the setting of our method.}
  \label{tab:supp-depth}
  \footnotesize
  \setlength{\tabcolsep}{4pt}
  \begin{tabular}{l c c c c c c}
    \toprule
    \textbf{Block} & \textbf{Disc.$\uparrow$} & \textbf{Cls.$\uparrow$} & \textbf{Loc.$\uparrow$} & \textbf{Desc.$\uparrow$} & \textbf{Ana.$\uparrow$} & \textbf{Avg$\uparrow$} \\
    \midrule
    Block 8          & 71.04 & 53.31 & 66.70 & 65.22 & 79.19 & 67.09 \\
    \rowcolor{ourrow} Block 16  & \textbf{71.91} & \textbf{54.67} & \textbf{70.65} & \textbf{65.87} & \textbf{79.90} & \textbf{68.60} \\
    Block 32         & 69.12 & 51.32 & 62.11 & 63.20 & 77.80 & 64.71 \\
    \bottomrule
  \end{tabular}
\end{table}

\subsection{Selection Score and Hyperparameters}
\label{sec:supp-score}

\noindent\textbf{Selection score.}
\Cref{tab:supp-score} varies the selection score at the same number of tokens per image, extending the score comparison in Sec.~4.4 of the main paper.
The normal memory matters most: the scores without it, the similarity $R_t$ alone (57.28) and the dissimilarity $1-R_t$ to the reference image (65.27), fall below every score with it.
With the memory, adding $R_t$ to $A_t$ lowers Avg to 65.98, whereas using $R_t$ as a weight, as in our method, raises it above the discrepancy alone (68.93 against 68.65).

\begin{table}[t]
  \centering
  \caption{Selection score variants on MMAD with \mbox{Qwen2.5-VL-7B}. Every score keeps the same number of tokens per image, reference pruning, and cue sentence. Mem.: the score uses the normal memory. Columns follow Table~1 of the main paper. The gray row marks the setting of our method.}
  \label{tab:supp-score}
  \footnotesize
  \setlength{\tabcolsep}{2.5pt}
  \begin{tabular}{l c c c c c c c}
    \toprule
    \textbf{Selection score} & \textbf{Mem.} & \textbf{Disc.$\uparrow$} & \textbf{Cls.$\uparrow$} & \textbf{Loc.$\uparrow$} & \textbf{Desc.$\uparrow$} & \textbf{Ana.$\uparrow$} & \textbf{Avg$\uparrow$} \\
    \midrule
    $R_t$                   &            & 57.89 & 40.48 & 62.15 & 52.53 & 73.35 & 57.28 \\
    $1{-}R_t$               &            & 67.82 & 52.40 & 64.15 & 63.53 & 78.45 & 65.27 \\
    $A_t$                   & \checkmark & 71.78 & 55.06 & 70.70 & 65.58 & \textbf{80.11} & 68.65 \\
    $A_t{+}R_t$             & \checkmark & 69.56 & 51.89 & 67.11 & 63.02 & 78.33 & 65.98 \\
    \rowcolor{ourrow} $A_t(0.5{+}0.5R_t)$ & \checkmark & \textbf{72.47} & \textbf{55.55} & \textbf{70.75} & \textbf{65.82} & 80.07 & \textbf{68.93} \\
    \bottomrule
  \end{tabular}
\end{table}

\noindent\textbf{Hyperparameters.}
\Cref{tab:supp-budget} changes one constant of our method at a time: the weight floor $\eta$ in $T_t=A_t(\eta+(1-\eta)R_t)$, $0.5$ in Eq.~(2) of the main paper, and the range $[\rho_{\min},\rho_{\max}]$, 5--25\%, and the anchors, $Q_{75}$ and $Q_{95}$, of the adaptive retention in Eq.~(5).
Our method is robust to these constants, as Avg stays between 68.48 and 69.26 across all variants, within 0.45 points of our method and well above the full input (66.41).
The retention variants mainly change the number of kept tokens, from $9.2\%$ to $18.4\%$, and the two variants above our method keep more tokens, $17.7\%$ and $18.4\%$.
All backbones in Table~2 of the main paper use these constants, with only their anchors calibrated on normal training images.

\begin{table}[t]
  \centering
  \caption{Hyperparameter sensitivity on MMAD with \mbox{Qwen2.5-VL-7B}. One constant of our method is changed at a time, with the others at the values of our method, and values are Avg (\%). Visual tokens is the mean share kept per image. Gray rows mark the setting of our method.}
  \label{tab:supp-budget}
  \footnotesize
  \begin{tabular}{@{}l l c c}
    \toprule
    \textbf{Hyperparameter} & \textbf{Value} & \textbf{Visual tokens} & \textbf{Avg$\uparrow$} \\
    \midrule
    \multirow{5}{*}{\shortstack[l]{Weight\\floor $\eta$}}
      & 0 ($A_tR_t$)                 & 13.4\% & 68.48 \\
      & 0.25                         & 13.4\% & 68.91 \\
      & \cellcolor{ourrow}0.5                    & \cellcolor{ourrow}13.4\% & \cellcolor{ourrow}68.93 \\
      & 0.75                         & 13.4\% & 68.74 \\
      & 1 ($A_t$)                    & 13.4\% & 68.65 \\
    \midrule
    \multirow{4}{*}{\shortstack[l]{Retention\\range}}
      & 5--15\%                      & 9.2\%  & 68.66 \\
      & \cellcolor{ourrow}5--25\%                & \cellcolor{ourrow}13.4\% & \cellcolor{ourrow}68.93 \\
      & 5--35\%                      & 17.7\% & 69.04 \\
      & 10--30\%                     & 18.4\% & 69.26 \\
    \midrule
    \multirow{3}{*}{Anchors}
      & $Q_{75}$ and $Q_{99}$        & 12.8\% & 68.85 \\
      & \cellcolor{ourrow}$Q_{75}$ and $Q_{95}$ & \cellcolor{ourrow}13.4\% & \cellcolor{ourrow}68.93 \\
      & $Q_{50}$ and $Q_{95}$        & 15.7\% & 68.90 \\
    \bottomrule
  \end{tabular}
\end{table}

\subsection{Reference-Token Selectors}
\label{sec:supp-reference}

\Cref{tab:supp-reference} keeps our query selection and changes only how the reference tokens are selected, applying the selectors of \Cref{sec:supp-impl-compared} at our number of reference tokens.
The reference image is needed, as removing it lowers Avg to 62.76, but it need not be kept whole, as keeping all its tokens gives 67.28, no more than our pruning (67.33).
At the same number of tokens, no selector exceeds the uniform grid, which we therefore use because it needs no scores or extra computation.

\begin{table}[t]
  \centering
  \caption{Reference-token selectors on MMAD with \mbox{Qwen2.5-VL-7B}. Only the selector for the reference tokens is changed, without the spatial cue, and values are Avg (\%). Categories follow Table~3 of the main paper, and Random is the mean of five seeds. The gray row marks the setting of our method.}
  \label{tab:supp-reference}
  \footnotesize
  \begin{tabular}{@{}l l c}
    \toprule
    \textbf{Category} & \textbf{Selector} & \textbf{Avg$\uparrow$} \\
    \midrule
    No pruning   & All tokens          & 67.28 \\
    No reference & Reference removed   & 62.76 \\
    \midrule
    \multirow{3}{*}{Simple}
      & Random                                  & 67.21 \\
      & \cellcolor{ourrow}Uniform grid          & \cellcolor{ourrow}\textbf{67.33} \\
      & Token norm                              & 66.49 \\
    \midrule
    \multirow{2}{*}{Attention}
      & FastV~\cite{chen2024fastv}              & 66.09 \\
      & VisionZip~\cite{yang2025visionzip}      & 66.45 \\
    \midrule
    Text-aware   & SparseVLM~\cite{zhang2025sparsevlm} & 66.16 \\
    Diversity    & DivPrune~\cite{alvar2025divprune}   & 66.96 \\
    Sensitivity  & ZOO-Prune~\cite{kim2026zooprune}   & 67.00 \\
    \midrule
    \multirow{3}{*}{Anomaly-aware}
      & LAVIDA~\cite{lavida2026}              & 66.82 \\
      & SETS (DINOv2)~\cite{vagpt2025}        & 66.73 \\
      & SETS (VLM)~\cite{vagpt2025}           & 66.79 \\
    \bottomrule
  \end{tabular}
\end{table}

\subsection{Spatial Cue}
\label{sec:supp-cue}

\Cref{tab:supp-cue} fixes the kept tokens and changes only the cell that the cue names.
Defect localization rises from 61.26 without the cue to 67.43 with the constant center cell and to 70.75 with the evidence cell of our method, but falls to 54.23 with a random cell.
The other four tasks change by at most 1.3 points.
The evidence cell contains part of the defect in $76.7\%$ of the anomalous images, against $26.7\%$ expected for a random cell.

\begin{table}[t]
  \centering
  \caption{Choice of the spatial cue cell on MMAD with \mbox{Qwen2.5-VL-7B}. Only the cell named by the spatial cue changes, with the kept tokens and the retention fixed. Random cell is the mean over five seeds. Columns follow Table~1 of the main paper. The gray row marks the setting of our method.}
  \label{tab:supp-cue}
  \footnotesize
  \setlength{\tabcolsep}{4pt}
  \begin{tabular}{l c c c c c c}
    \toprule
    \textbf{Cue location} & \textbf{Disc.$\uparrow$} & \textbf{Cls.$\uparrow$} & \textbf{Loc.$\uparrow$} & \textbf{Desc.$\uparrow$} & \textbf{Ana.$\uparrow$} & \textbf{Avg$\uparrow$} \\
    \midrule
    No cue           & \textbf{72.97} & \textbf{56.42} & 61.26 & 65.56 & \textbf{80.44} & 67.33 \\
    Center           & 72.74 & 55.66 & 67.43 & 65.07 & 80.19 & 68.22 \\
    Random cell      & 72.20 & 55.14 & 54.23 & \textbf{66.04} & 79.91 & 65.50 \\
    \rowcolor{ourrow} Evidence  & 72.47 & 55.55 & \textbf{70.75} & 65.82 & 80.07 & \textbf{68.93} \\
    \bottomrule
  \end{tabular}
\end{table}

\section{Qualitative Results}
\label{sec:supp-qual}

\subsection{Comparison with Generic Selectors}
\label{sec:supp-qual-compare}

\begin{figure*}[p]
  \centering
  \includegraphics[width=\textwidth]{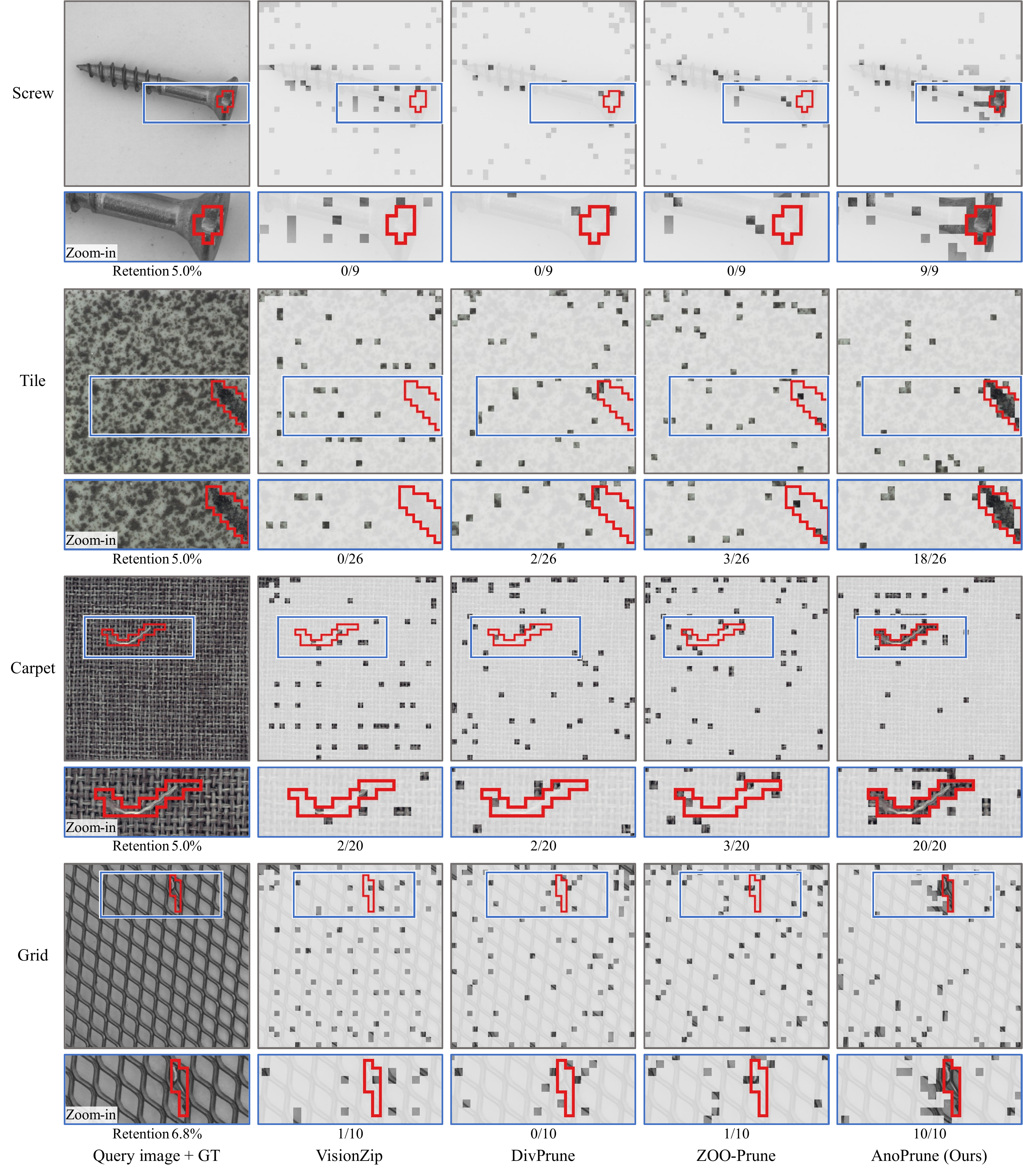}
  \caption{Qualitative comparison of token selection on MVTec AD. Every selector keeps the same number of query tokens per image, set by the retention ratio of our method given below the query image. The fraction below each selector is the number of defect tokens it keeps out of all defect tokens. Dropped tokens are faded, the ground-truth defect is outlined in red, and blue boxes mark the zoom-in regions.}
  \label{fig:supp-qual-mvtecad}
\end{figure*}

\begin{figure*}[t]
  \centering
  \includegraphics[width=\textwidth]{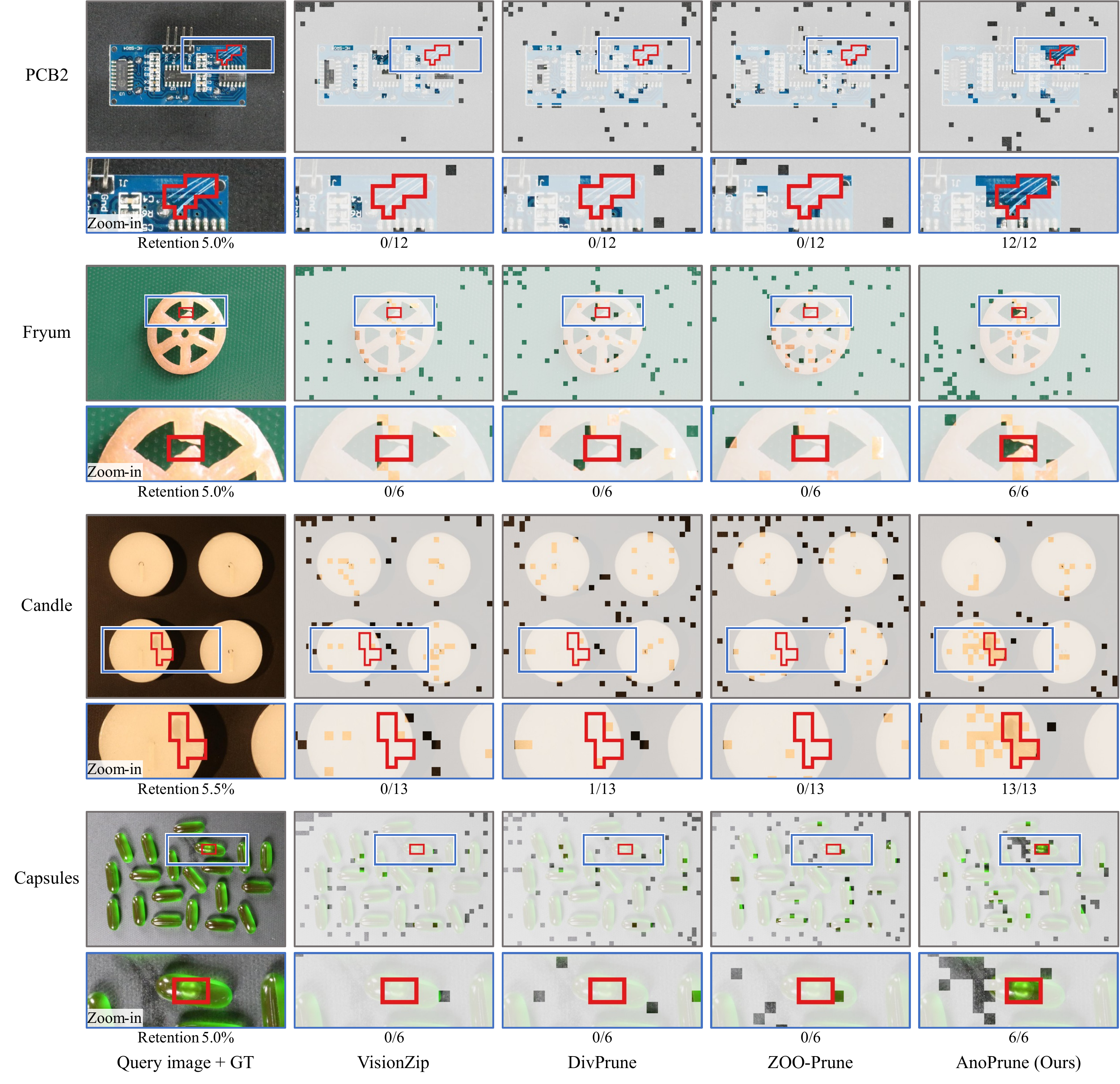}
  \caption{Qualitative comparison of token selection on VisA. Every selector keeps the same number of query tokens per image, set by the retention ratio of our method given below the query image. The fraction below each selector is the number of defect tokens it keeps out of all defect tokens. Dropped tokens are faded, the ground-truth defect is outlined in red, and blue boxes mark the zoom-in regions.}
  \label{fig:supp-qual-visa}
\end{figure*}

\begin{figure*}[t]
  \centering
  \includegraphics[width=\textwidth]{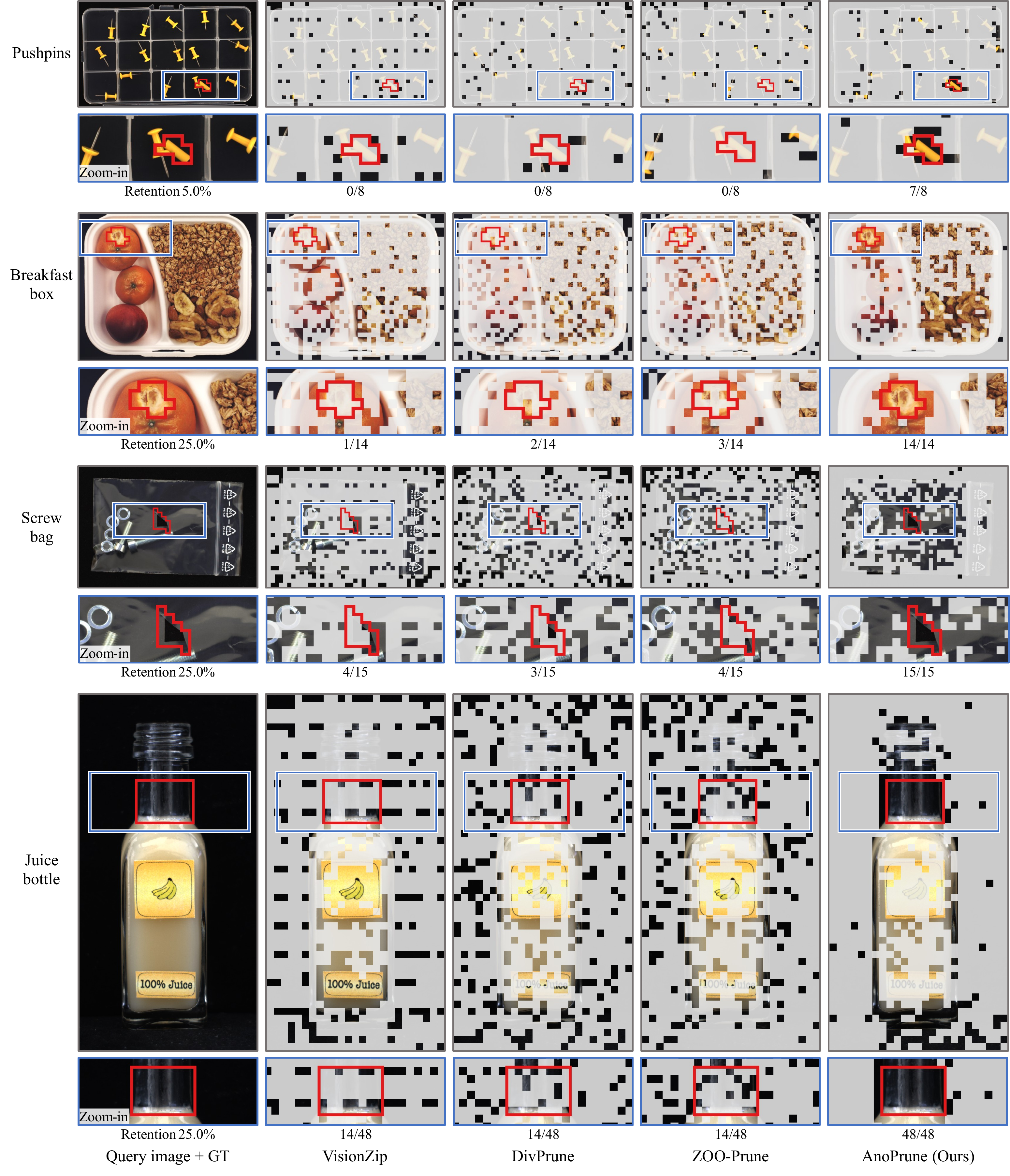}
  \caption{Qualitative comparison of token selection on MVTec LOCO. Every selector keeps the same number of query tokens per image, set by the retention ratio of our method given below the query image. The fraction below each selector is the number of defect tokens it keeps out of all defect tokens. Dropped tokens are faded, the ground-truth defect is outlined in red, and blue boxes mark the zoom-in regions.}
  \label{fig:supp-qual-loco}
\end{figure*}

\begin{figure*}[t]
  \centering
  \includegraphics[width=\textwidth]{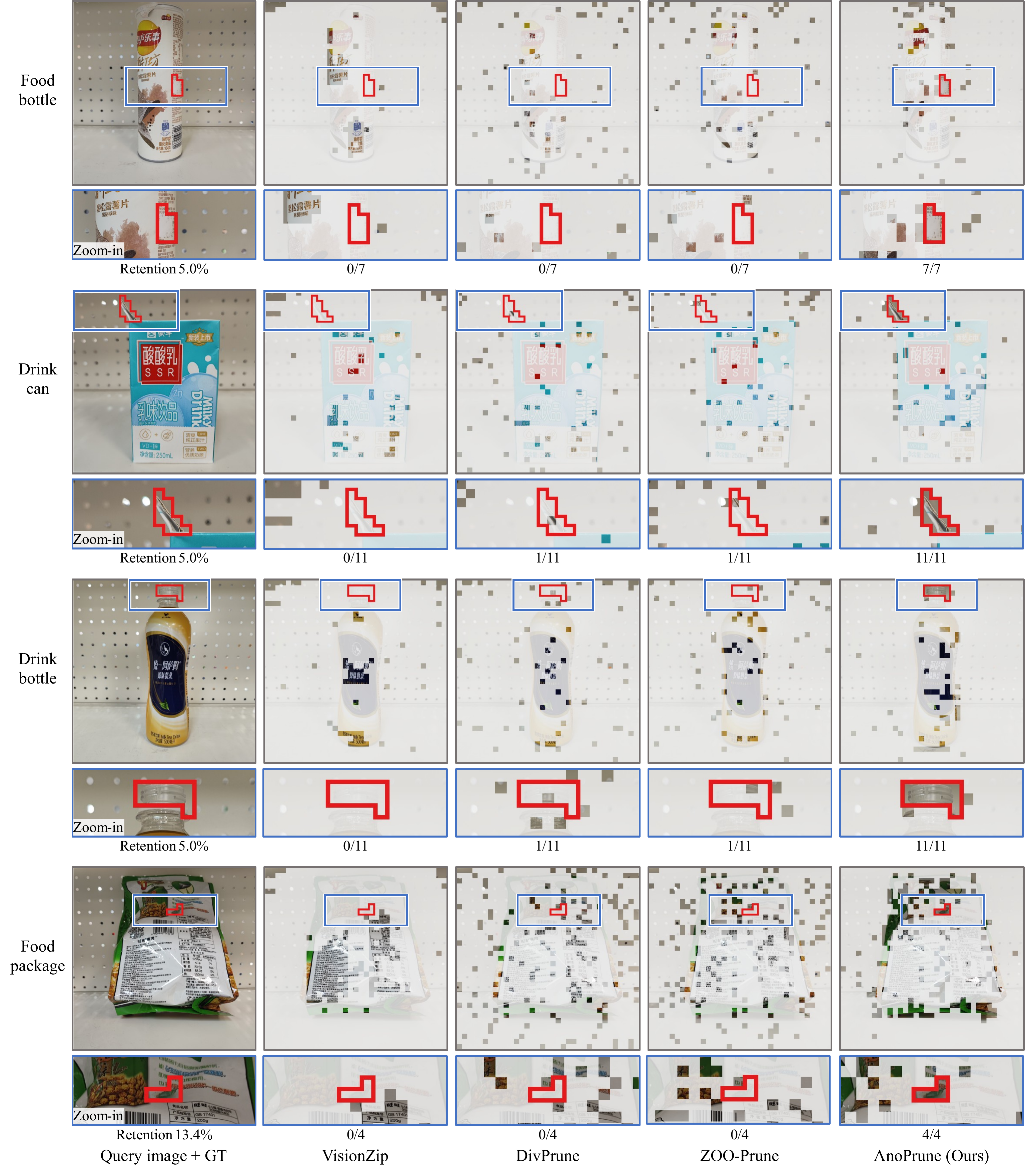}
  \caption{Qualitative comparison of token selection on GoodsAD. Every selector keeps the same number of query tokens per image, set by the retention ratio of our method given below the query image. The fraction below each selector is the number of defect tokens it keeps out of all defect tokens. Dropped tokens are faded, the ground-truth defect is outlined in red, and blue boxes mark the zoom-in regions.}
  \label{fig:supp-qual-goodsad}
\end{figure*}

\Cref{fig:supp-qual-mvtecad,fig:supp-qual-visa,fig:supp-qual-loco,fig:supp-qual-goodsad} compare our method with VisionZip, DivPrune, and ZOO-Prune on the four source datasets of MMAD with Qwen2.5-VL-7B, at the same number of query tokens per image set by our adaptive retention, with the ground-truth defects drawn only for visualization.
The generic selectors spend their tokens on normal content, such as the background, repeated textures, circuit components, busy regions, and printed labels, and miss small or thin defects.
Our method keeps most of the defect tokens instead, from a stray thread on a carpet to the empty neck of an underfilled juice bottle, a logical anomaly.

\subsection{Adaptive Retention}
\label{sec:supp-qual-retention}

\Cref{fig:supp-qual-retention} shows small, medium, and large defects of three products and the tokens that our method keeps for them.
In these examples, the retention ratio grows with the defect size, from 5.0--6.0\% to 13.9--17.3\% and then the $25\%$ cap, and our method keeps over $90\%$ of the defect tokens in each image.
This follows the design of Sec.~3.4 of the main paper, which sets the retention ratio from the spatial coherence of the discrepancy map, as a large defect tends to form a large coherent region of deviating patches.

\subsection{Failure Cases and Limitations}
\label{sec:supp-qual-failure}

\begin{figure*}[p]
  \centering
  \includegraphics[width=0.93\textwidth]{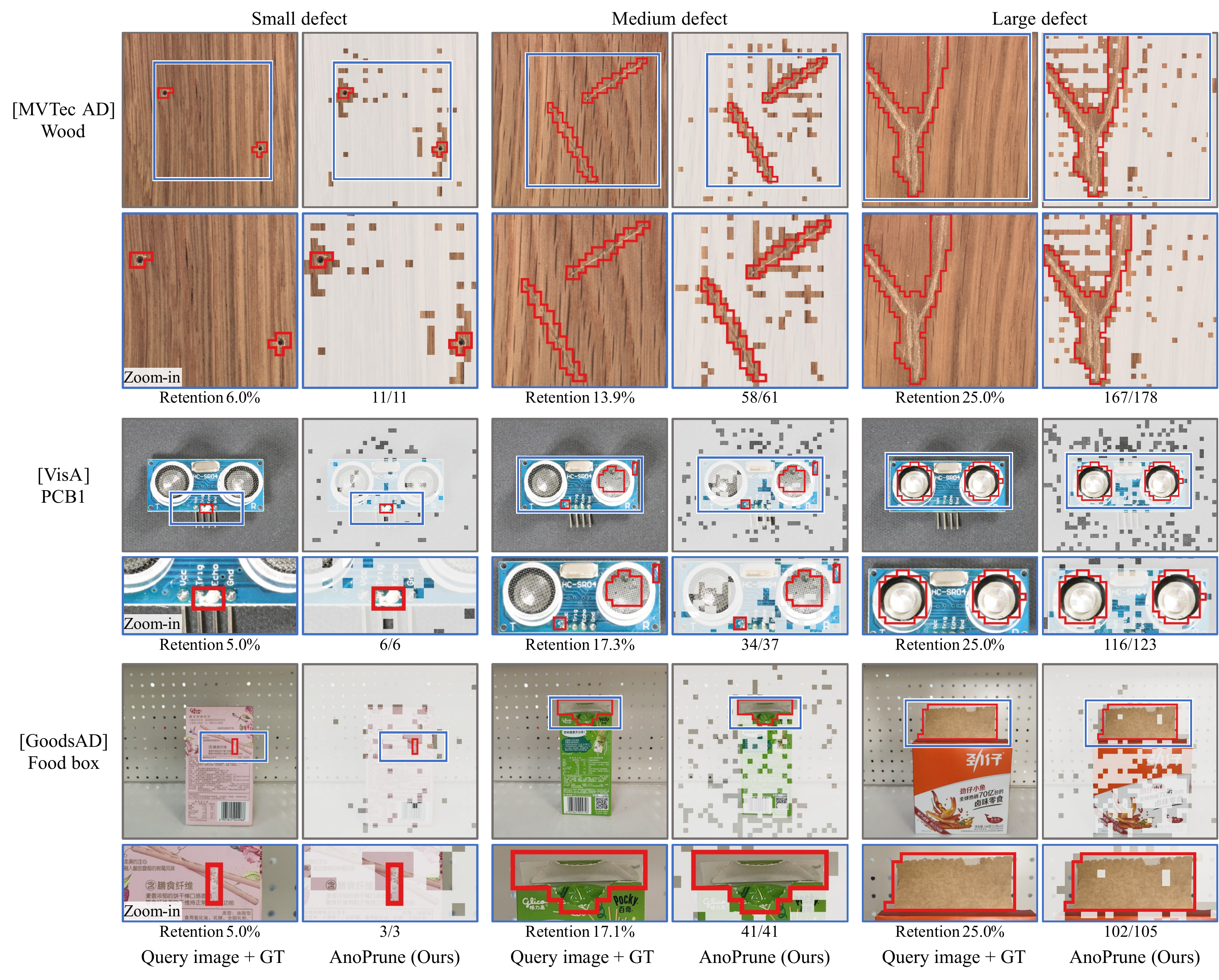}
  \caption{Adaptive retention across defect sizes. Small, medium, and large defects of three products, each shown as the query image with the ground-truth defect and the query tokens kept by our method. The retention ratio is given below each query image, and the fraction below our tokens is the number of defect tokens kept out of all defect tokens. Dropped tokens are faded, the ground-truth defects are outlined in red, and blue boxes mark the zoom-in regions.}
  \label{fig:supp-qual-retention}
  \includegraphics[width=\textwidth]{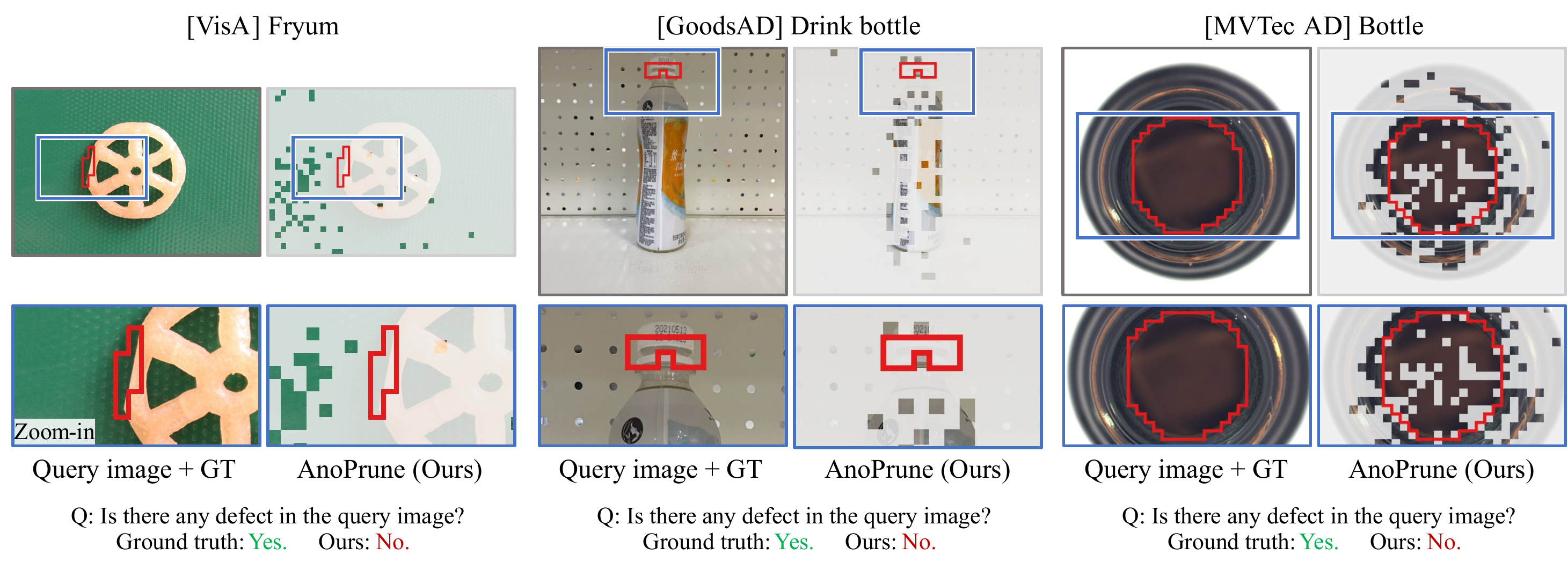}
  \caption{Failure cases of our method. The question, the ground truth, and the answer of our method are given below each example. Dropped tokens are faded, the ground-truth defects are outlined in red, and blue boxes mark the zoom-in regions.}
  \label{fig:supp-qual-failure}
\end{figure*}

\Cref{fig:supp-qual-failure} shows three anomalous images on which our method answers that there is no defect.
On the fryum and the drink bottle, the kept tokens lie on normal structures, the textured background and the label, and none lies on the small defect, which the full input also misses.
The third case has a large defect that covers $17\%$ of the query tokens, and even at the $25\%$ cap our selection keeps only 128 of its 174 defect tokens, whereas the full input answers correctly.

A likely reason for the first two is that the normal memory does not cover the full variation of these structures, so they receive a higher discrepancy than the small defects.
The third shows the limitation for large defects noted in Sec.~4.3 of the main paper.
However, complete misses like the first two are rare, accounting for only $1.2\%$ of our wrong answers on anomalous images.
In the remaining $98.8\%$ of wrong answers, our selection keeps at least one defect token, as in the third case.
Thus, most failures are not caused by the complete removal of defect tokens, and $78\%$ of the remaining errors are also observed with the full input.
A larger or more diverse normal memory and a higher cap for large defects could address these failures, which we leave for future work.

\end{document}